\pdfoutput=1 %
\documentclass[lettersize,journal]{IEEEtran}

\usepackage{amsmath,amsfonts,amssymb}
\usepackage{mathtools}
\usepackage{array}
\usepackage{booktabs}
\usepackage{graphicx}
\usepackage[caption=false,font=normalsize,labelfont=sf,textfont=sf]{subfig}
\newcommand{\tablenote}[1]{\par\vspace{3pt}{\footnotesize #1\par}}
\usepackage{textcomp}
\usepackage{stfloats}
\usepackage{algorithm}
\usepackage{algpseudocode}
\usepackage{capt-of}
\usepackage[numbers,sort&compress]{natbib}
\usepackage{url}
\usepackage{xcolor}
\usepackage{siunitx}
\usepackage[colorlinks=true,allcolors=blue]{hyperref}
\usepackage[capitalize,noabbrev]{cleveref}

\graphicspath{{figures/}}

\newcommand{\parencite}{\citep}
\newcommand{\textcite}{\citet}

\definecolor{referencegrey}{gray}{0.55}

\begin{document}
\bstctlcite{IEEEexample:BSTcontrol} %

\title{Belief in Hand: Purely Tactile Object Reorientation\\from Unknown Initial Poses}

\author{Lennart~R\"ostel,
        Johannes~Pitz,
        Leon~Sievers,
        and~Berthold~B\"auml
\thanks{Project website: \href{https://aidx-lab.org/belief-in-hand}{aidx-lab.org/belief-in-hand}. The authors are with the Learning AI for Dextrous Robots Lab, Technical University of Munich, Germany, and the Institute of Robotics and Mechatronics, German Aerospace Center (DLR), Germany. lennart.roestel@tum.de, berthold.baeuml@tum.de}}

\markboth{}{R\"ostel \MakeLowercase{\textit{et al.}}: Belief in Hand: Purely Tactile Object Reorientation from Unknown Initial Poses}

\IEEEaftertitletext{%
\vspace{-0.5\baselineskip}%
\noindent\begin{minipage}{\textwidth}
    \centering
    \includegraphics[width=0.96\textwidth]{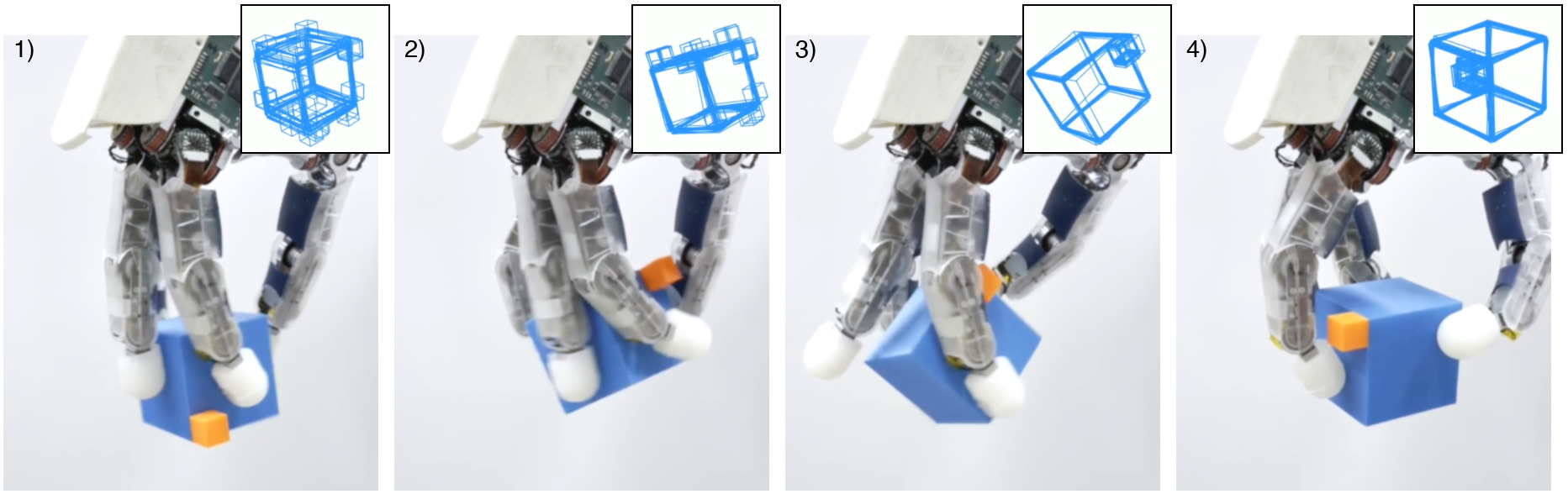}
    \captionof{figure}{
    Purely tactile, goal-conditioned in-hand manipulation without vision or initial pose information. To achieve the desired goal pose, the agent must first identify the object's pose through contact, inferred from joint-level position and torque measurements, and then reorient the object to the goal pose. The agent presented in this work learns this task from scratch in simulation, with emergent information-seeking behaviour.
    The images show a goal-conditioned in-hand manipulation rollout on the DLR-Hand~II~\parencite{butterfass2001dlrhand2}.
    The estimated belief over the object pose (particles) is shown as blue wireframes on top.
    1) At the start, the same measurement is consistent with multiple object poses, leading to a multimodal belief over the object configuration.
    2) After some manipulation, a number of hypotheses have been ruled out, but the object pose is still ambiguous and the belief remains spread over the remaining ones.
    3) After further in-hand manipulation, contact with the small orange cube disambiguates the pose and the belief collapses to a single mode. The policy learns to seek such disambiguating contacts (\cref{sec:results-sim}).
    4) With the pose identified, the agent successfully reorients the object to the desired goal pose.}
    \label{fig:pose-ambiguity}
\end{minipage}
\vspace{0.5\baselineskip}}

\maketitle

\begin{abstract}
We study purely tactile, goal-conditioned in-hand reorientation: a multi-fingered robotic hand manipulates an object to a desired goal pose using only joint position and torque measurements, without vision.
Unlike prior work, we give the agent no information about the initial object pose, so it must identify the pose through manipulation before it can reorient the object, all without dropping it.
Our agent combines a learned particle-filter state estimator with a reinforcement learning policy conditioned on the full particle belief, both trained jointly from shared experience in simulation.
Training is made efficient by a scalable off-policy actor-critic variant that exploits privileged information without imitation, and by a flow-matching particle filter trained from single-step objectives.
Information-seeking behaviour emerges from the task reward alone, where the policy seeks disambiguating contacts while the belief is uncertain.
The agent reaches a success rate of \qty{92}{\percent} in simulation and transfers zero-shot to a torque-controlled humanoid hand, reorienting challenging objects with success rates of \qty{76}{\percent} to \qty{95}{\percent}.

\end{abstract}

\begin{IEEEkeywords}
Dexterous manipulation, in-hand manipulation, reinforcement learning, state estimation, force and tactile sensing.
\end{IEEEkeywords}

\section{Introduction}
\label{sec:introduction}

\IEEEPARstart{R}{eorienting} objects within a multi-fingered robotic hand, without supporting surfaces, is a key skill and a prerequisite for many downstream manipulation tasks.

Yet, reliably achieving such dexterous in-hand manipulation is hard for compounding reasons: contact dynamics are governed by intermittent, frictional interactions, often subject to parameter and state uncertainty. The task is long-horizon with unrecoverable failures, particularly without supporting surfaces, where any imprecise action may cause the object to fall out of the hand.

This work goes beyond prior work on this task by using neither vision nor any other source of absolute pose information during manipulation, nor prior information about the initial object pose:
We study the problem of \emph{purely tactile} in-hand manipulation, in which the object pose is not directly measured but must be inferred purely from contacts between the fingers and the object.
In particular, in this work, contact is inferred implicitly through joint-level position and torque sensing alone, with no dedicated tactile sensors.

This setting is desirable and highly relevant in practice, since the requirement for vision adds cost and complexity.
However, the purely tactile setting also makes the problem of in-hand manipulation much more challenging due to \emph{partial observability}:
At any point in time, many object poses may be consistent with the same measurement, so the belief
over the object's configuration can be genuinely multimodal (\cref{fig:pose-ambiguity}), presenting a particular challenge for state estimation.

The absence of absolute information also reshapes the control problem.
Strategies that are optimal under perfect state knowledge may produce configurations in which the object state cannot be inferred through contact, leading to permanent loss of observability and consequent task failure~\parencite{roestel2023ecrl}.
A purely tactile agent must therefore act robustly in the face of irreducible uncertainty and manipulate the object so as to preserve or even \emph{cause} observability through contact.

Prior work on purely tactile, goal-conditioned in-hand reorientation assumed that the initial object pose is known when manipulation starts~\parencite{pitz2023modular, roestel2023ecrl}.
In this paper, we address the considerably harder setting in which this assumption is dropped:
When given \emph{no prior information} about the object pose, the agent has to first identify the object pose to be able to achieve its reorientation goal, all under highly uncertain conditions and while not dropping the object.
To our knowledge, we show for the first time that this task can be learned successfully by giving the policy access to a rich belief estimate, and that active state estimation behaviour emerges during training from the task objective alone.
The behaviour is transferred zero-shot to the real system. To our knowledge, this is the first real-world demonstration of such a task.

Specifically, the contributions of this paper are:
\begin{itemize}
    \item A \emph{belief-factored agent} where a learned state estimator keeps a particle belief over the full hand-object state, and a feedforward policy conditioned on it through an attention-based belief encoder, giving the policy rich uncertainty information for decision-making (\cref{sec:approach}).
    \item A scalable learned state estimator, the \emph{flow-matching denoising particle filter} (FMDPF), which uses flow matching to learn an observation model and fuses it with a learned stochastic dynamics model to maintain a particle belief over the system state. It is trainable from single-step objectives and thus suited for high-throughput training in the loop with the policy (\cref{sec:fmdpf}).
    \item \emph{Disentangled tandem Q-learning} (DTQ), a simple but principled off-policy reinforcement learning variant that learns deployable policies from partial observations while making effective use of privileged information during training: a privileged policy is trained alongside the deployable policy on shared experience, while separate value functions keep the deployable objective free of imitation terms, also when the optimal behaviours under full and partial observation differ (\cref{sec:dtq}).
    \item An experimental study in simulation showing that the combined method learns the task of fully blind in-hand reorientation with a high success rate, where teacher-student distillation fails and end-to-end recurrent policies show no learning progress. We show that information-seeking behaviour emerges from the simple task reward alone, and that the explicit belief makes the learned behaviour interpretable and allows composing it with prior information at test time (\cref{sec:results-sim}).
    \item Zero-shot sim-to-real transfer to the DLR-Hand~II, reorienting four challenging, non-convex objects from unknown initial poses to given 3D goal orientations (\cref{sec:results-real}).
\end{itemize}

\section{Related Work}
\label{sec:related}

\subsection{In-Hand Manipulation}
\label{sec:rw-manipulation}

Classically, model-based methods approach in-hand manipulation via grasp kinematics, force closure and finger gaiting through explicit contact modes, assuming accurate knowledge of contact locations, object models and poses~\parencite{okamura2000overview}, and thus frequently struggle with the uncertainties encountered in the real world~\parencite{billard2019trends}.
This picture has changed with learning-based approaches, specifically deep reinforcement learning, which, for the first time, could produce robust control strategies for in-hand cube reorientation~\parencite{OpenAI2018-yi} and later for solving a Rubik's cube~\parencite{OpenAI2019-hs}.
For the task of continuously rotating about a fixed axis, \textcite{sievers2022learning} showed for the first time in-hand reorientation of a cube \emph{in the air}, i.e.\ without supporting surfaces, requiring permanent force closure, using the torque-controlled DLR-Hand~II~\parencite{butterfass2001dlrhand2}.
Further works rotate diverse objects from proprioception~\parencite{Qi2022-va}, adding vision~\parencite{Qi2023-th}, binary touch~\parencite{Yin2023-tw} or high-resolution tactile sensing~\parencite{yang2024anyrotate}.
In the above works, stopping the controller at a desired orientation was left to the human operator.
To estimate the object state, most work addressing goal-conditioned in-hand reorientation relies on vision or privileged state from external tracking systems~\parencite{OpenAI2018-yi, OpenAI2019-hs, Handa2022-rc, Chen2021-oo, Chen2023-mq, qi2025simple}.
Goal-conditioned, purely tactile (i.e. without vision or other privileged information) in-hand reorientation was first shown in~\textcite{pitz2023modular}, and subsequently extended to consecutive goals~\parencite{roestel2023ecrl}, multiple shapes~\parencite{pitz2024shape}, and an autonomous grasp-reorientation pipeline~\parencite{roestel2025composing}.
In all of these works, the belief was initialized from a known initial object pose.
To our knowledge, this paper is the first to address goal-conditioned, purely tactile reorientation without such a pose prior.

\subsection{Learning with Privileged Information under Partial Observability}
\label{sec:rw-rl}

\begin{figure*}[t]
    \centering
    \includegraphics[width=0.76\textwidth]{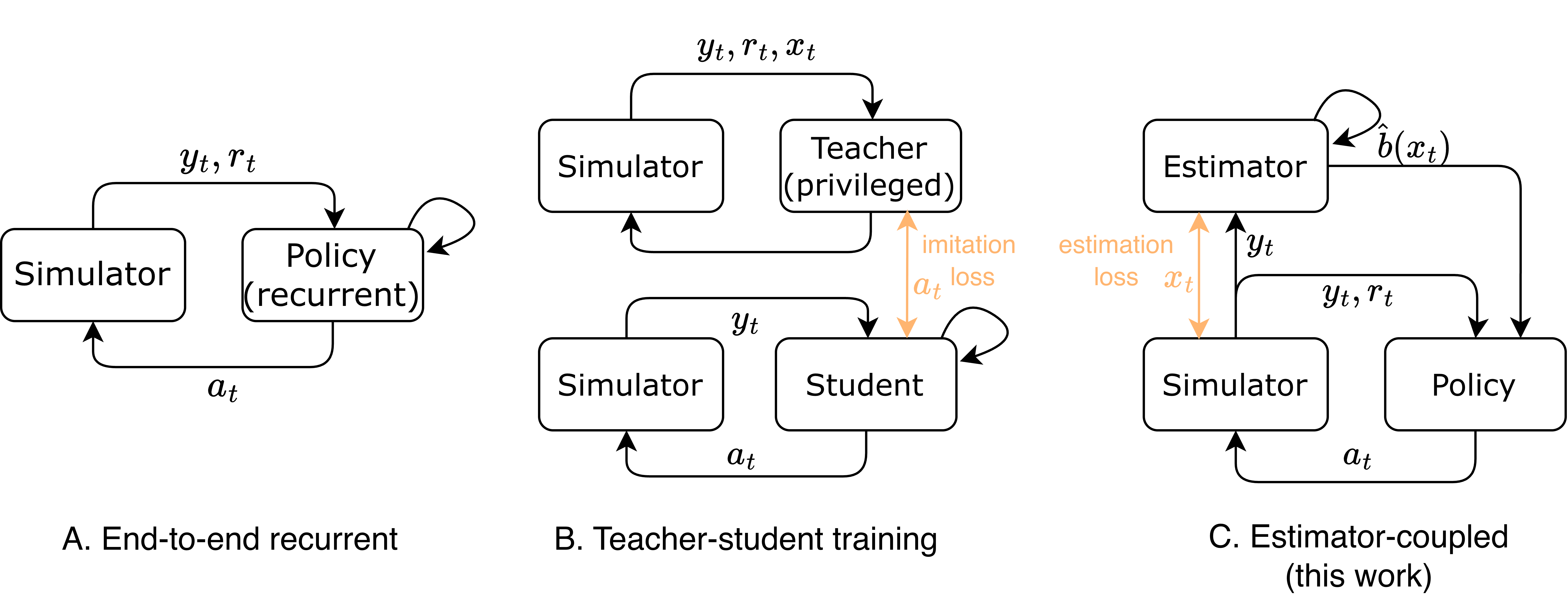}
    \caption{Schema comparison for learning in partially observable tasks.
    \textbf{A:} \emph{End-to-end} approaches learn purely from task reward $r_t$ and observations $y_t$, folding the estimation problem into a policy with recurrent memory.
    \textbf{B:} \emph{Teacher-Student} training schemes also deploy recurrent policies, but learn them by imitating a privileged \emph{Teacher} which is trained on the (easier) fully observable process conditioned on the ground-truth state $x$.
    \textbf{C:} \emph{Estimator-coupled} training schemes as used in this work:
    The estimator recursively maintains an explicit belief representation $\hat{b}_t(x)$, which is consumed by a feedforward policy.
    The estimator is trained in a supervised manner by regressing the ground-truth state $x$, while the policy is trained purely via reinforcement learning on the task reward.}
    \label{fig:arch-diag}
\end{figure*}

Learned in-hand manipulation policies are commonly trained in massively parallel GPU simulations~\parencite{newton2025} and transferred to real robots using domain randomization~\parencite{tobin2017domainrand, OpenAI2018-yi, sievers2022learning}.
Randomization, however, leaves significant uncertainty in dynamics and measurements, and the privileged state available in simulation is missing at deployment.
The approaches discussed in the following differ in how inference over the hidden state is implemented, and whether it is implicit or explicit (\cref{fig:arch-diag}).

\emph{End-to-end} RL approaches often perform this inference implicitly in the memory of a recurrent policy trained from the task reward~\parencite{Heess2015-ka,OpenAI2018-yi}, which remains difficult in practice and prone to suboptimal solutions.

Teacher-student training paradigms~\parencite{lee2020learning, chen2020learning} first train a \emph{teacher} policy on privileged information and then distill it into a (typically recurrent) \emph{student} that imitates the actions of the teacher, as done for in-hand manipulation in~\parencite{Chen2021-oo, Qi2022-va, Chen2023-mq}.
This, however, rests on the assumption that the privileged state can adequately be recovered from the student's observation history at deployment.
Otherwise, the student learns the teacher's actions averaged over states consistent with observations, which can result in arbitrarily poor behaviours in the partially observable task~\parencite{weihs2021imitationgap, warrington2021robust}.
Notably, this is the case in purely tactile in-hand manipulation: When the object pose is observable only through contact, a policy trained on privileged state learns behaviours which do not allow adequate state inference at deployment~\parencite{roestel2023ecrl}.
Recent variants constrain the teacher towards behaviour the student can reproduce~\parencite{messikommer2025student, li2026guided} or add an RL term to the student objective~\parencite{nguyen2022cosil}, but retain imitation as the student's learning signal.
This work avoids distillation altogether and instead couples an estimator of the physical state with a partially observing policy during training.

Policies conditioned on a particle belief have also been studied in DVRL~\parencite{igl2018dvrl} and DPFRL~\parencite{ma2020discriminative}, where latent particles are trained end-to-end from the RL objective.
In contrast, the particles in this work are hypotheses of the physical state, learned by supervised regression in simulation, which makes the belief interpretable and composable with prior information~(\cref{sec:experiments}).
The classic QMDP approximation~\parencite{littman1995qmdp} averages the action values of the fully observed MDP over the belief and, like policies distilled from a privileged teacher, cannot produce information-gathering behaviour.

Beyond distillation, privileged information has been used in RL in various ways, most commonly in privileged critic learning~\parencite{pinto2018asymmetric, baisero2022unbiased}.
\textcite{schwab2019simultaneously} additionally train feature-based and vision-based policies from a single replay buffer with input-masked, weight-shared networks, similar to the approach in this work. However, they assume that each observation set alone forms a Markov state of the physical system, in which case both optimal behaviours coincide.
Scaffolder~\parencite{hu2024scaffolder} applies privileged exploration and learning targets to partially observable domains within a model-based agent.
In both, the privileged policy optimizes its own objective independently.
DTQ~(\cref{sec:dtq}) as used in this work is a simple but principled model-free off-policy alternative without imitation terms or schedules: a deployable and a privileged policy are trained simultaneously purely by RL on shared experience, with coupled value objectives for the two policies to keep data generated from the privileged policy relevant to the partially observing learner.

\textcite{feldbaum1960dual} first observed that a controller in an unobserved system needs to balance two purposes: driving the system and probing it to reduce uncertainty.
Methods that learn such probing, or active sensing~\parencite{bajcsy1988active, margolis2023asmp}, typically add information gathering as an explicit objective and thus require predefined trade-offs between exploration and task-objective rewards.
Recently, \textcite{tirumala2025soccer} showed active perception behaviour in recurrent policies trained end-to-end for humanoid soccer, which learn to turn the head to follow the ball without explicit perception rewards.
Purely tactile in-hand manipulation is a particularly challenging setting for information gathering as the exploratory actions themselves \emph{consist of} contact-rich manipulation, while avoiding dropping the object under high uncertainty.
In~\cref{sec:experiments} we show that information-seeking behaviour can emerge from the task alone when exploration is necessary to solve it, without the need for additional objectives or reward shaping.

\subsection{Tactile State Estimation}
\label{sec:rw-estimation}

Unlike work that estimates object shape and pose from vision-based tactile sensors~\parencite{suresh2024neuralfeels}, we assume neither vision nor high-resolution tactile sensing, but rely only on joint-level position and torque measurements.
Under such sparse measurements, together with symmetries of the manipulated objects and geometric uncertainties, the posterior over the object state may be high-entropy and often multimodal.
Particle filters are the classic answer to representing arbitrary posterior distributions and have been used early on to infer object poses from touch in static or quasi-static settings~\parencite{petrovskaya2011globaltouch, koval2015manifoldpf, wirnshofer2019state}.
However, capturing the contact-induced dynamics of in-hand manipulation with model-based methods requires rolling out a full rigid body simulation for each particle~\parencite{wirnshofer2019state}, and particle starvation requires the design of appropriate proposal distributions~\parencite{koval2015manifoldpf}.

These difficulties have motivated the adoption of \emph{learning-based} methods for state estimation, amortizing solutions to computationally expensive inference from training data.
Generic sequence models such as recurrent neural networks~\parencite{OpenAI2018-yi, OpenAI2019-hs} or transformers~\parencite{vaswani2017attention} have a tendency to overfit to the sequences presented during training, and lack the structure of classical Bayesian filters, making composition and modification of learned models after training difficult.
\emph{Differentiable Bayesian filters}~\parencite{jonschkowski2018dpf, kloss2021howtotrain, roestel2022stateestimator} keep the algorithmic structure of Bayesian filtering but require unrolling predictions through timesteps via backpropagation through time, in the case of differentiable particle filters \emph{for each particle}.

Generative models can be used to represent such complex beliefs in particle filters.
DiffPF~\parencite{wan2026diffpf} and FPPF~\parencite{nagda2026fppf} sample particles from a single diffusion~\parencite{ho2020ddpm} or flow-matching~\parencite{lipman2022flow} model conditioned jointly on the dynamics context and the current observation, whereas ContactFlowFilter~\parencite{han2026contactflowfilter} mixes samples from an observation-conditioned flow and a motion model.
In contrast, the denoising particle filter (DnPF)~\parencite{roestel2026denoising} learns dynamics and observation models separately and combines them only at inference, which allows composition with additional priors at test time.
Both are trained from \emph{single-step} objectives, making in-the-loop training efficient.
The FMDPF (\cref{sec:fmdpf}) is a variant of the DnPF that adopts flow matching, shown to be more efficient than diffusion in the image domain~\parencite{lipman2022flow}, and fuses both models in closed form at each flow step.

\section{Belief-Factored Agents}
\label{sec:approach}

Our goal is to learn agents that act successfully in partially observable domains, where the state of the system cannot be measured directly and must be inferred from a history of noisy, incomplete observations.
This section introduces the notation used throughout the paper (\cref{sec:pomdp}) and describes our high-level approach of factoring the agent into a learned state estimator and a policy conditioned on its belief (\cref{sec:approach-overview}).
The concrete algorithms for learning the estimator and the policy are described in \cref{sec:fmdpf,sec:dtq}, respectively, and their application to tactile in-hand manipulation in \cref{sec:inhand}.

\subsection{Background: Partially Observable Markov Decision Processes}
\label{sec:pomdp}
We consider a controlled dynamical system with state $x_t \in \mathcal{X}$, actions $a_t \in \mathcal{A}$ and observations $y_t \in \mathcal{Y}$. \Cref{sec:inhand-setup} instantiates these quantities for tactile in-hand manipulation.
The Bayesian model can be factorized into a \emph{dynamics model} $\varphi(x_t \mid x_{t-1}, a_t)$, predicting how a state $x_{t-1}$ evolves to the next timestep given action $a_t$,
and an \emph{observation model} $\ell(y_t \mid x_t)$ assigning a likelihood to an observation $y_t$ under a state hypothesis $x_t$.
The agent receives a scalar reward signal $r_t = r(x_{t-1}, x_t, a_t)$ (for goal-conditioned tasks, $r$ additionally depends on the goal $g_t$, \cref{sec:inhand-reward}), and the optimal action at each timestep should be chosen to maximize the discounted future return $G_t = \sum_{k \ge 0} \gamma^{k} r_{t+k}$ with discount factor $\gamma \in [0,1)$.
As the agent does not see the state directly, but only has access to observations $y_t\in\mathcal{Y}$ generated by the observation model $\ell(y_t \mid x_t)$, this is a \emph{partially observable} Markov decision process (POMDP).
In contrast to a fully observed Markov decision process (MDP), in a POMDP the optimal policy does not depend only on the current observation but on the \emph{whole history} of inputs and actions $y_{1:t}, a_{1:t}$.
This history can be summarized by the posterior over the state given the history of observations $y_{1:t}$ and actions $a_{1:t}$, often referred to as the \emph{belief}
\begin{equation}
  b_t(x_t) = p(x_t \mid y_{1:t}, a_{1:t}),
  \label{eq:belief}
\end{equation}
which can be maintained recursively from $b_{t-1}$ using the well-known Bayes filter equation~\parencite{thrun2005probabilistic}:
\begin{equation}
  b_t(x_t) = \eta\, \ell(y_t \mid x_t)
    \int \varphi(x_t \mid x_{t-1}, a_t)\, b_{t-1}(x_{t-1})\, \mathrm{d}x_{t-1},
  \label{eq:bayesfilter}
\end{equation}
where $\eta$ is a normalizing constant and $b_0 = p(x_0)$ is a prior over initial states.

Two consequences of POMDPs are worth pointing out.
First, any POMDP can be transformed into an MDP by considering the policies conditioned on the belief $b_t$ as a sufficient statistic~\parencite{kaelbling1998pomdp}, which removes the need to condition directly on the whole history $y_{1:t}, a_{1:t}$.
Second, $b_t$ is not a ``plug-in'' replacement for the true state $x_t$: the optimal policy for an MDP with knowledge of $x$ is not optimal for the POMDP in general, which is especially the case for the highly partially observable problem of tactile in-hand manipulation studied in this paper.

Moreover, solving \cref{eq:bayesfilter} in continuous state spaces is intractable in general, mainly because $b_t$ is infinite-dimensional.
We denote any finite-dimensional approximation of the belief as $\hat{b}_t$.

\subsection{Approach}
\label{sec:approach-overview}
We factor the agent into two learned components with separation of concerns (\cref{fig:arch-diag}C):
\begin{enumerate}
    \renewcommand{\labelenumi}{\Alph{enumi})}
    \item An \emph{estimator} $E_\psi$ with parameters $\psi$ recursively maintains an approximate
    belief $\hat{b}_t$ online from incoming observations and actions
    \begin{equation}
        \hat{b}_t = E_\psi(\hat{b}_{t-1}, a_t, y_t).
    \end{equation}
    The estimator is trained in a supervised manner by regressing the ground-truth states $x_t$ in simulation.
    \item A \emph{policy} $\pi_{\theta}(a_{t+1} \mid y_t, \hat{b}_t, g_t)$ with parameters $\theta$ maps the belief, recent observation, and the
    goal to the next action in the environment.
    The policy is learned by reinforcement learning maximizing the sum of future task rewards $r_t$ in simulation (\cref{sec:pomdp}).
\end{enumerate}
Conditioning the controller on an explicit belief estimate $\hat{b}_t$ is a key design choice characterizing the approach in this paper.
As the belief $b_t$ is a sufficient statistic for acting optimally under partial observability
(\cref{sec:pomdp}), the separation loses nothing w.r.t.\ end-to-end learning approaches (see \cref{sec:rw-rl}) insofar as $\hat{b}_t$ approximates $b_t$ sufficiently well.
Under large state uncertainty, the belief can be highly multimodal, so rather than a point estimate we condition the policy on the full set of $N$ state hypotheses (particles) $\hat{b}_t = \{x_t^{(i)}\}_{i=1}^N$ maintained by the estimator (\cref{sec:fmdpf}) through a permutation-invariant, attention-based belief encoder $H_b$ (see \cref{app:agent}).
This allows the agent to act appropriately under large ambiguity, e.g.\ by taking actions that disambiguate the state.

In particular, we find that to obtain robust and performant behaviour, the components must be learned \emph{together} rather than in isolation:
The estimator must be trained on states the policy actually visits, and the controller must steer the system to make the state observable or be robust to uncertain estimates otherwise.
We resolve this by training the estimator and the policy \emph{concurrently} on shared rollouts as in \emph{estimator-coupled reinforcement learning} (ECRL)~\parencite{roestel2023ecrl}, which we describe in more detail in \cref{sec:inhand}.

\section{Flow-Matching Denoising Particle Filter}
\label{sec:fmdpf}
This section introduces a novel learning-based state estimator suitable for high-dimensional, non-linear systems such as tactile in-hand manipulation, the \emph{flow-matching denoising particle filter} (FMDPF).
FMDPF can be considered a flow-matching variant of the previously proposed denoising particle filter (DnPF)~\parencite{roestel2026denoising}, which learns an implicit observation model using flow matching rather than score matching, and replaces score-addition in \emph{noise-space} by progressive closed-form Gaussian fusion in \emph{data-space}.

\subsection{\texorpdfstring{Background: Particle Filtering and Flow Matching}{Background: Particle Filtering and Flow Matching}}
We first briefly review particle filtering and flow matching, on which the FMDPF builds. The results in this subsection are standard~\parencite{doucet2001smcpractice, lipman2022flow, liu2022rectified, chen2023geometries}.

\paragraph{Particle filtering}
For non-Gaussian and possibly multimodal beliefs, \emph{particle filters} represent the belief as a set of weighted particles $\hat{b}_t = \{x_t^{(i)}, w_t^{(i)}\}_{i=1}^{N}$.
\Cref{eq:bayesfilter} can then be solved iteratively by importance sampling, drawing new particles from a \emph{proposal} $x_t^{(i)}\sim q(x_t \mid x_{t-1}^{(i)}, a_t, y_t)$ and updating the (normalized) weights as
\begin{equation}
  w_t^{(i)} \propto w_{t-1}^{(i)}\,
  \frac{\ell(y_t \mid x_t^{(i)})\, \varphi(x_t^{(i)} \mid x_{t-1}^{(i)}, a_t)}
       {q(x_t^{(i)} \mid x_{t-1}^{(i)}, a_t, y_t)}.
  \label{eq:weights}
\end{equation}

\paragraph{Flow matching}
Flow matching~\parencite{lipman2022flow, liu2022rectified} models a data distribution $p_1$ by transforming samples $z_0$ of a \emph{base} distribution $p_0$, here $\mathcal{N}(0, I)$, into samples $z_1 \sim p_1$ along the \emph{linear interpolant}
\begin{equation}
  z_\lambda = (1-\lambda)\, z_0 + \lambda\, z_1
  \label{eq:fm-interpolant}
\end{equation}
with \emph{flow time} $\lambda \in [0,1]$.
Integrating $\mathrm{d}z_\lambda / \mathrm{d}\lambda = v(z_\lambda, \lambda)$ with the vector field $v(z_\lambda, \lambda) = \mathbb{E}\left[\, z_1 - z_0 \mid z_\lambda \,\right]$ from $\lambda=0$ to $\lambda=1$ transports a draw $z_0 \sim p_0$ into a sample of $p_1$~\parencite{liu2022rectified}.
We denote the density $p(z_1 \mid z_\lambda, \lambda)$ as the \emph{denoising posterior}. With its expectation $\hat{z}_1(z_\lambda, \lambda) = \mathbb{E}\left[ z_1 \mid z_\lambda \right]$, the vector field becomes
\begin{equation}
  v(z_\lambda, \lambda) = \frac{\hat{z}_1(z_\lambda, \lambda) - z_\lambda}{1 - \lambda}.
  \label{eq:fm-denoiser}
\end{equation}
It can thus be estimated by training a neural network $D(z_{\lambda}, \lambda)$ to regress the clean state $z_1$ from its noisy interpolant $z_{\lambda}$
\begin{equation}
  \mathcal{L} =
  \mathbb{E}_{z_1, z_0, \lambda \sim \mathcal{U}[0,1]}
  \left\lVert\, z_1 - D(z_\lambda, \lambda) \,\right\rVert^2
  \label{eq:fm-loss}
\end{equation}
or, alternatively, by maximizing the likelihood of the denoising posterior.
Conditional distributions $p(x \mid y)$ are modelled by conditioning the denoising network on the observation $y$~\parencite{ho2021classifierfree}.
On manifolds such as the rotations $\mathrm{SO}(3)$, \emph{Riemannian flow matching}~\parencite{chen2023geometries} uses the interpolant $z_\lambda = z_0 \boxplus \lambda\,(z_1 \boxminus z_0)$ with generalized addition $\boxplus$ and subtraction $\boxminus$ given by the exponential and logarithmic maps~\parencite{hertzberg2013manifold}.

\subsection{Construction}
We now construct the FMDPF by combining the above two ideas: we use flow matching to learn an implicit observation model, and we use it to sample from a proposal distribution in a particle filter.
FMDPF represents the belief by a set of (equally weighted) particles $\hat{b}_t = \{x_t^{(i)}\}_{i=1}^N$, each representing a hypothesis of the system state $x_t \in \mathcal{X}$.
In each timestep, the recursive filter \cref{eq:bayesfilter} suggests redrawing particles $i$ from the product of the observation likelihood $\ell$ and mixture over dynamics priors~$\varphi$:
\begin{equation}
\begin{aligned}
x_t^{(i)}
&\sim q\big(x_t \mid \hat{b}_{t-1}, a_t, y_t\big) \\
&\propto \ell\big(y_t \mid x_t\big)\,
\frac{1}{N}\sum_{j=1}^N \varphi\big(x_t \mid x^{(j)}_{t-1}, a_t\big),
\end{aligned}
\label{eq:fmdpf-target}
\end{equation}
which, in terms of particle filtering, is equivalent to taking the next posterior directly as the proposal distribution $q$, such that particles remain equally weighted.
While classically sampling from a product of two densities is not tractable in general, the FMDPF makes such proposals tractable by moving them into a learned flow.

Specifically, using the \emph{observation posterior} $p(x_t \mid y_t) \propto p(x_t)\,\ell(y_t \mid x_t)$, FMDPF targets the proposal
\begin{equation}
\begin{aligned}
x_t^{(i)}
&\sim \hat{q}_i\big(x_t \mid \hat{b}_{t-1}, a_t, y_t\big) \\
&\propto
p\big(x_t \mid y_t\big)\,
\sum_{j=1}^N \alpha_{ij} \varphi\big(x_t \mid x^{(j)}_{t-1}, a_t\big),
\end{aligned}
\label{eq:fmdpf-proposal}
\end{equation}
which differs from \cref{eq:fmdpf-target} in two ways:
\begin{enumerate}
\item The mixture weights $\alpha_{ij}$ with $\sum_j \alpha_{ij} = 1$ are introduced to allow interpolation between mixture and ancestor sampling:
At $\alpha_{ij} = 1/N$ the proposal resembles the full posterior \cref{eq:fmdpf-target}, where each particle $i$ is informed equally by all previous particles $j$.
At $\alpha_{ij} = \delta_{ij}$, the proposal only considers the particle's own ancestor, which is known as the \emph{optimal proposal} in particle filtering as it minimizes the variance of the importance weights~(\cref{eq:weights}) conditioned on the particle's ancestor~\parencite{doucet2000smc}.
In preliminary experiments, we found that the latter choice is more robust in practice, so we use it throughout this paper, writing $\hat{q}_i\big(x_t \mid \hat{b}_{t-1}, a_t, y_t\big) = \hat{q}\big(x_t \mid x^{(i)}_{t-1}, a_t, y_t\big)$ from here on.
\item By using the observation posterior in place of the observation likelihood, the samples are biased towards the state marginal $p(x_t)$.
As argued in~\textcite{roestel2026denoising} in the context of sequential filtering with learned models, this bias turns out to be important for avoiding accumulative model drift by keeping predictions on the manifold of data seen during training.\footnote{
Beyond keeping recursive predictions in-distribution, the value of $p(x)$ can be understood by considering that in physically constrained systems, $p(x)$ implicitly defines the manifold of \emph{feasible system states}.
For example, in the case of a dexterous hand manipulating an object, $p(x)>0$ only for states $x$ that satisfy rigid contact constraints between the fingers and the object, as well as any kinematic constraints such as joint limits.
We show that the learned flow implicitly captures such constraints in~\cref{fig:dnpf-prior-posterior}.}
\end{enumerate}

In the following we consider an update for a single timestep~$t$ and particle~$i$, corresponding to the flow endpoint $z_1=x_t^{(i)}$, i.e.\ the flow interpolates ``within'' a single timestep.
By~\cref{eq:fm-denoiser} we can sample from~\cref{eq:fmdpf-proposal} by integrating a vector field derived from its denoising posterior, which at each flow time $\lambda$ can be written as a product
\begin{equation}
    \label{eq:fmdpf-denoising-posterior}
    \hat{q}(z_1 \mid z_{\lambda}, \lambda, y_t, x_{t-1}^{(i)}, a_t)
    \propto
    q_{\ell}(z_1 \mid z_{\lambda}, \lambda, y_t)\,
    \varphi(z_1 \mid x_{t-1}^{(i)}, a_t),
\end{equation}
where $q_{\ell}$ is the denoising posterior of $p(x_t \mid y_t)$.

To make \cref{eq:fmdpf-denoising-posterior} tractable, we proceed by approximating both factors as \emph{locally} Gaussian
\begin{align}
\varphi(z_1 \mid x_{t-1}^{(i)}, a_t) &\approx \mathcal{N}_{\mathcal{X}}\Big(z_1;
\mu_\varphi(x_{t-1}^{(i)}, a_t), \Sigma_{\varphi}(x_{t-1}^{(i)}, a_t)\Big),
\label{eq:fmdpf-gaussian-prior}
\\
q_{\ell}(z_1 \mid z_{\lambda}, \lambda, y_t) &\approx \mathcal{N}_{\mathcal{X}}\Big(z_1;
\mu_\ell(z_{\lambda}, \lambda, y_t), \Sigma_{\ell}(z_{\lambda}, \lambda, y_t)\Big),
\label{eq:fmdpf-gaussian-obs}
\end{align}
where $\mu(\cdot)$ and $\Sigma(\cdot)$ indicate data-dependent means and covariances, respectively, and $\mathcal{N}_{\mathcal{X}}(z; \mu, \Sigma)$ denotes a Gaussian in the tangent space of $\mathcal{X}$ at $\mu$.
As a product of Gaussian factors, the denoising posterior~\cref{eq:fmdpf-denoising-posterior} is itself Gaussian and can be obtained in closed form.

\begin{figure}[t]
    \centering
    \includegraphics[width=\linewidth]{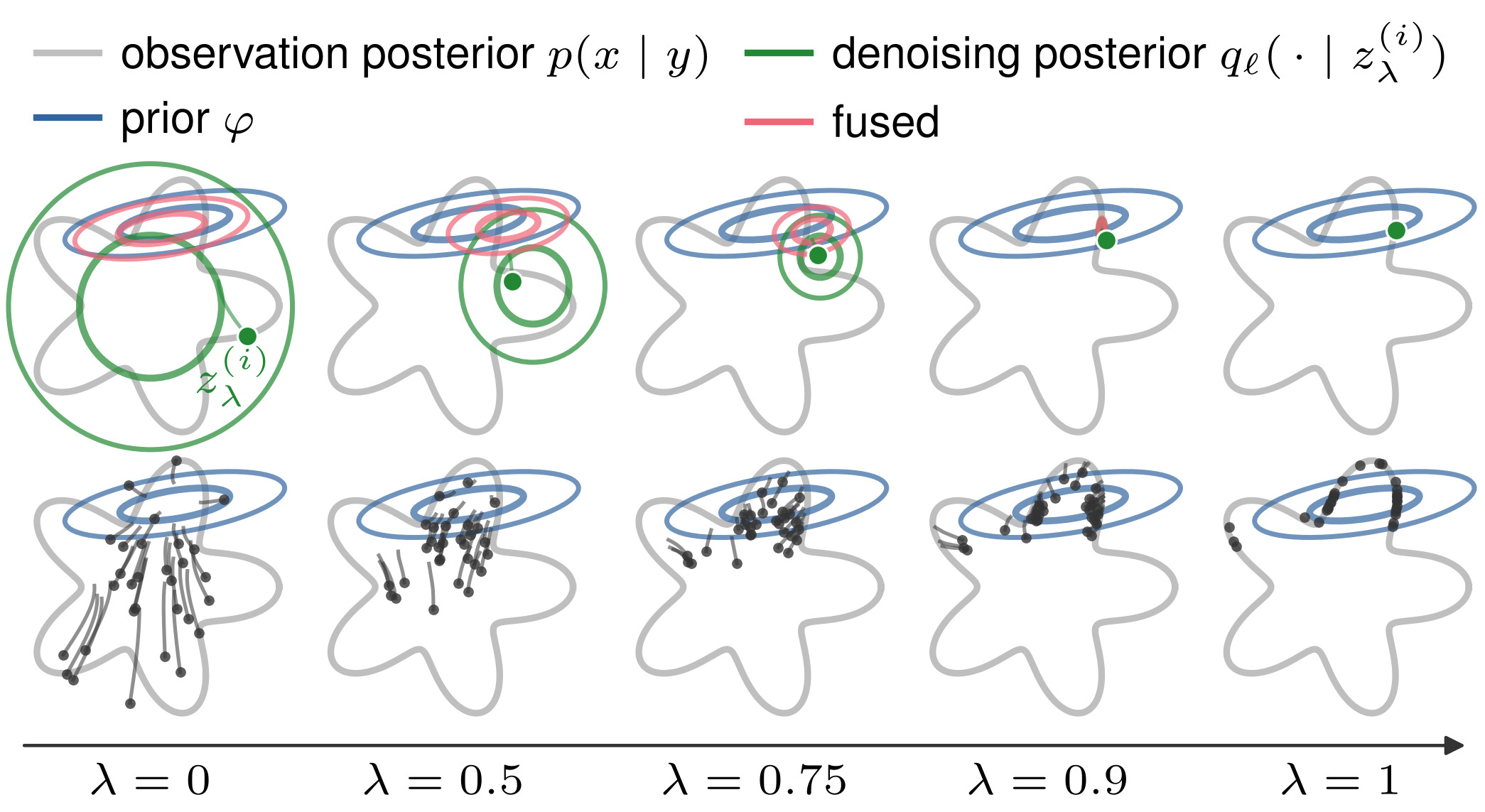}
    \caption{Illustration of Gaussian denoising posterior fusion on a toy example.
    The inference fuses the observation posterior, concentrated on the star-shaped manifold (grey), with a Gaussian prior $\varphi$ (blue).
    \textbf{Top:} following the inference process for a single particle $z_{\lambda}^{(i)}$ (green dot), the flow model predicts the Gaussian denoising posterior $q_{\ell}(\cdot \mid z_{\lambda}^{(i)})$ (green lines), reevaluated at each integration step (one per frame).
    The fused denoising target (red) is the precision-weighted mean of the prior and the denoising posterior (\cref{eq:fmdpf-fuse}), with covariance shrinking $\rightarrow 0$ over the course of the flow.
    \textbf{Bottom:} drawing multiple samples with this process, each particle (black dots) evolves independently conditioned on its base draw at $\lambda=0$, yielding final samples on the star manifold and near the prior.}
    \label{fig:fmdpf-fusion-strip}
\end{figure}

Before moving on, note the \emph{scope} of the Gaussianities introduced above:
$\varphi(z_1 \mid x_{t-1}^{(i)}, a_t)$ is anchored at the previous particle position $x_{t-1}^{(i)}$ where the relative stochasticity is typically small compared to the global posterior.
$q_{\ell}(z_1 \mid z_{\lambda}, \lambda, y_t)$ is defined globally, but its approximation is made \emph{per-noise-level} $\lambda$ and is reevaluated at every integration point along the flow (\cref{fig:fmdpf-fusion-strip}).
The fused target thus can move nonlinearly over the course of the update, and particles started from different base draws can be transported into different posterior modes.
The filter derived from this construction therefore tracks non-Gaussian, multimodal posteriors despite its Gaussian machinery.

\subsection{Learned Components}
We learn the two components in \cref{eq:fmdpf-gaussian-prior,eq:fmdpf-gaussian-obs} from data using single-step log-likelihood objectives:
\begin{enumerate}
    \item The stochastic \textbf{dynamics model} $\varphi(z_1 \mid x_{t-1}^{(i)}, a_t)$ is the tangent-space Gaussian of \cref{eq:fmdpf-gaussian-prior}, with mean and covariance
    \begin{equation}
        \begin{gathered}
        \mu_{\varphi} = x_{t-1}^{(i)} \boxplus \Delta_\varphi(x_{t-1}^{(i)}, a_t), \\
        \Sigma_{\varphi} = \operatorname{diag}\sigma^2_\varphi(x_{t-1}^{(i)}, a_t),
        \end{gathered}
    \label{eq:fmdpf-dyn}
    \end{equation}
    with heads $\Delta_\varphi$ and $\sigma^2_\varphi$ from a shared network conditioned on $(x_{t-1}^{(i)}, a_t)$,
    where $\Delta_\varphi$ predicts the tangent space residual w.r.t.\ $x_{t-1}^{(i)}$ and $\sigma^2_\varphi$ parametrizes a diagonal covariance matrix predicted in log-space.
    The model is learned by minimizing the tangent-space negative log-likelihood over transitions $(x_{t-1}, a_t, x_t)$ drawn from a replay buffer $\mathcal{D}$ of simulated transitions (\cref{sec:inhand-loop})
    \begin{equation}
    \mathcal{L}_{\varphi} = \mathbb{E}_{\mathcal{D}}\Big[\big\lVert x_t \boxminus \mu_{\varphi}\big\rVert^2_{\Sigma_{\varphi}^{-1}} + \log\det\Sigma_{\varphi}\Big].
    \label{eq:fmdpf-dyn-nll}
    \end{equation}
    \item The \textbf{flow model} approximating the denoising posterior $q_{\ell}(z_1 \mid z_{\lambda}, \lambda, y_t)$ is composed of an \emph{observation encoder} $H_{\ell}(y_t) = h_{y_t}$ predicting an embedding vector $h_{y_t}$ used to condition the \emph{denoising network}
    $(\mu_\ell, \sigma^2_\ell) = D_{\ell}(z_{\lambda}, \lambda, h_{y_t})$
    predicting mean $\mu_\ell$ and diagonal covariance $\Sigma_{\ell} = \operatorname{diag}\sigma^2_\ell$ of the Gaussian approximation in~\cref{eq:fmdpf-gaussian-obs}.
    The encoder and denoising networks are trained jointly to predict the clean-state denoising posterior using Riemannian flow matching~\parencite{chen2023geometries} with base draws $z_0 \sim p_0$, endpoints $z_1=x_t$ and the geodesic interpolant $z_\lambda = z_0 \boxplus \lambda\,(z_1 \boxminus z_0)$:
    \begin{equation}
    \mathcal{L}_{\ell} = \mathbb{E}_{(x_t,y_t),z_0,\lambda}\Big[\big\lVert x_t \boxminus \mu_\ell\big\rVert^2_{\Sigma_{\ell}^{-1}} + \log\det\Sigma_{\ell}\Big]
    \label{eq:fmdpf-nll}
    \end{equation}
    with $(x_t,y_t)\sim\mathcal{D}$, $z_0\sim p_0$ and $\mu_\ell = \mu_\ell(z_{\lambda}, \lambda, y_t)$.
    During training, we zero-out the conditioning $h_{y_t}$ sporadically to later be able to sample from the state marginal $p(x)$ using the same model~\parencite{ho2021classifierfree} (see also \cref{fig:dnpf-prior-posterior}).
\end{enumerate}

\subsection{Inference}
Sampling from~\cref{eq:fmdpf-proposal} reduces to computing the Gaussian moments and precision-weighted fusion at each denoising step $\lambda$.
Concretely, in tangent space around $\mu_{\ell}$, the mean $\bar{z}_1=\bar{z}_1(z_{\lambda}, \lambda)$ and covariance $\bar\Sigma$ of the denoising posterior~\cref{eq:fmdpf-denoising-posterior}
can be obtained using standard Gaussian fusion as
\begin{equation}
\mathbb{E}_{\hat{q}}[z_1 \mid z_\lambda, \lambda] = \bar{z}_1 = \mu_{\ell} \boxplus \bar\Sigma\,\Lambda_{\varphi}\,\nu,
\quad
\bar\Sigma = \big(\Lambda_{\ell} + \Lambda_{\varphi}\big)^{-1},
\label{eq:fmdpf-fuse}
\end{equation}
with innovation $\nu = \mu_{\varphi} \boxminus \mu_{\ell}$ and precisions $\Lambda_{\varphi} = \Sigma^{-1}_{\varphi}, \Lambda_{\ell} = \Sigma^{-1}_{\ell}$.
We can then use $\bar{z}_1$ to integrate the probability flow along discrete points $\lambda_1 < \dots < \lambda_J = 1$ by geodesic Euler steps
\begin{equation}
z_{\lambda_{j+1}} = z_{\lambda_j} \boxplus \frac{\lambda_{j+1} - \lambda_j}{1 - \lambda_j}\big(\bar{z}_1 \boxminus z_{\lambda_j}\big),
\label{eq:fmdpf-euler}
\end{equation}
starting at $\lambda_1=0$ with initial samples drawn from the base distribution $z_0 \sim p_0$ ($\mathcal{N}(0, I)$ for Euclidean components, uniform on $\mathrm{SO}(3)$).
When part of the state is known at initialization ($t=0$), these dimensions can be held fixed during the initial sampling pass as in inpainting~\parencite{lugmayr2022repaint}.

The resulting algorithm for one timestep is summarized in \cref{alg:fmdpf}.
In our implementation, $D_\ell$ conditions on the observation encoding $h_{y_t}=H_{\ell}(y_t)$ through FiLM layers~\parencite{perez2018film}, where at inference $h_{y_t}$ is computed once per timestep and shared across particles and flow steps (such that the cost of the observation processing is independent of the number of particles, see also \textcite{roestel2026denoising}).

\begin{algorithm}[t]
\caption{One update of the flow-matching denoising particle filter.}
\label{alg:fmdpf}
\begin{algorithmic}[1]
\Require belief $\hat{b}_{t-1} = \{x_{t-1}^{(i)}\}_{i=1}^N$, action $a_t$,
    observation $y_t$, steps
    \mbox{$0 = \lambda_1 < \dots < \lambda_J = 1$}
\Ensure belief $\hat{b}_t = \{x_t^{(i)}\}_{i=1}^N$
\State $h_{y_t} \gets H_{\ell}(y_t)$
    \Comment{shared encoding}
\For{$i = 1, \dots, N$}\Comment{for each particle}
    \State $\mu_{\varphi} \gets x_{t-1}^{(i)} \boxplus \Delta_\varphi(x_{t-1}^{(i)}, a_t)$
        \Comment{\cref{eq:fmdpf-dyn}}
    \State $\Sigma_{\varphi} \gets \operatorname{diag}\sigma^2_\varphi(x_{t-1}^{(i)}, a_t)$
    \State $z_0 \sim p_0$,\quad
        $z \gets z_0$ \Comment{base draw}
    \For{$j = 1, \dots, J-1$} \Comment{denoising steps}
        \State $(\mu_{\ell}, \Sigma_{\ell}) \gets D_{\ell}(z, \lambda_j, h_{y_t})$
            \Comment{\cref{eq:fmdpf-gaussian-obs}}
        \State $\bar{z}_1 \gets \mu_{\ell} \boxplus
            \big(\Lambda_{\ell} + \Lambda_{\varphi}\big)^{-1}\Lambda_{\varphi}\,\nu$
            \Comment{\cref{eq:fmdpf-fuse}}
        \State $z \gets z \boxplus
            \frac{\lambda_{j+1} - \lambda_j}{1 - \lambda_j}\,\big(\bar{z}_1 \boxminus z\big)$
            \Comment{\cref{eq:fmdpf-euler}}
    \EndFor
    \State $x_t^{(i)} \gets z$
        \Comment{updated particle}
\EndFor
\end{algorithmic}
\end{algorithm}

A common problem in Bayesian filtering is that wrong but nearly deterministic dynamics priors ($\Sigma_{\varphi}$ small)
can dominate the fusion~\cref{eq:fmdpf-fuse}, which, especially in combination with wrong initialization, can lead to poorly approximated beliefs.
In \textcite{roestel2026denoising} this is addressed by a constraint imposed on a proxy of the learned particle likelihood.
In the flow-matching variant presented here, we instead directly use the measurement innovation
$\nu$ to adjust the influence of the dynamics prior on the final sample, allowing the observation posterior to inform updated particles even with nominally deterministic dynamics.
We refer to \cref{app:fmdpf} for details.

Note that even under the optimal proposal~\cref{eq:fmdpf-proposal}, exact sequential Monte Carlo would retain the factor $p(y_t \mid x^{(i)}_{t-1}, a_t)$ as importance weights (\cref{eq:weights}).
Empirically, sampling from the approximated optimal proposal without reweighting, together with the dynamics-adjusting fusion above, yields a robust and performant particle filter variant as shown in \cref{sec:experiments}.

Notably, inference in the FMDPF is highly parallelizable and we find that few discretization steps suffice to sample the flow (we use $J=10$ in our experiments).
The inference runtime was measured to be $\sim$\qty{10}{\milli\second} on a low-end GPU (T400) for $N=20$ particles, allowing real-time filtering.
We refer to \cref{app:fmdpf} for implementation details and hyperparameters.

\section{Disentangled Tandem Q-Learning}
\label{sec:dtq}

Compared to the MDP with privileged information (e.g.\ ground-truth state available only in simulation), the partially observed decision problem is typically not only much harder to learn, but, critically, induces a \textit{different optimal policy}:
Acting optimally under uncertainty might entail being robust to state ambiguity or gathering information rather than acting directly towards a goal.
This difference in target behaviour undermines the standard approaches to exploiting privileged simulator state:
standard teacher-student distillation~\parencite{chen2020learning, lee2020learning, Chen2021-oo}
imitates the privileged behaviour, which is in general the wrong objective for the deployable policy.
Asymmetric actor-critic~\parencite{pinto2018asymmetric, baisero2022unbiased} uses privileged information only in the critic, however, exploration is left entirely to the unprivileged policy.
In contrast, \emph{disentangled tandem Q-learning} (DTQ) presented in this section leverages privileged information for exploration and representation building, while obtaining strong deployable policies addressing the original POMDP.
The core idea of DTQ is to train two policies, privileged and deployable, simultaneously with fully shared off-policy
experience (and shared network backbones). The privileged policy drives exploration, while the action-value functions for the two policies are disentangled in asymmetric bootstrapping paths, and a coupling term can keep the privileged behaviour relevant to the deployable policy.

\subsection{Setup}
We split the information a policy may condition on into two groups: the
\emph{deployable input} $s^D$, available both in simulation and on hardware, and
the \emph{privileged input} $s^P$, available only in simulation. We train a
deployable policy $\pi^D(\cdot \mid s^D)$ on the deployable input alone (the policy $\pi_\theta$ of \cref{sec:approach}, used at deployment) and a
privileged policy $\pi^P(\cdot \mid s^D, s^P)$ that additionally observes the
privileged input.
For brevity we write $\pi^k$ for either policy, $k \in \{D, P\}$.
To be concrete, in this paper the deployable input $s^D_t = [\,y_t, \hat{b}_t, g_t\,]$ stacks the current proprioceptive measurement $y_t$, the belief $\hat{b}_t$ maintained by the estimator, and the current goal $g_t$, while the privileged input is the ground-truth simulation state, $s^P_t = x_t$.

\begin{figure}[t]
    \centering
    \includegraphics[width=\linewidth]{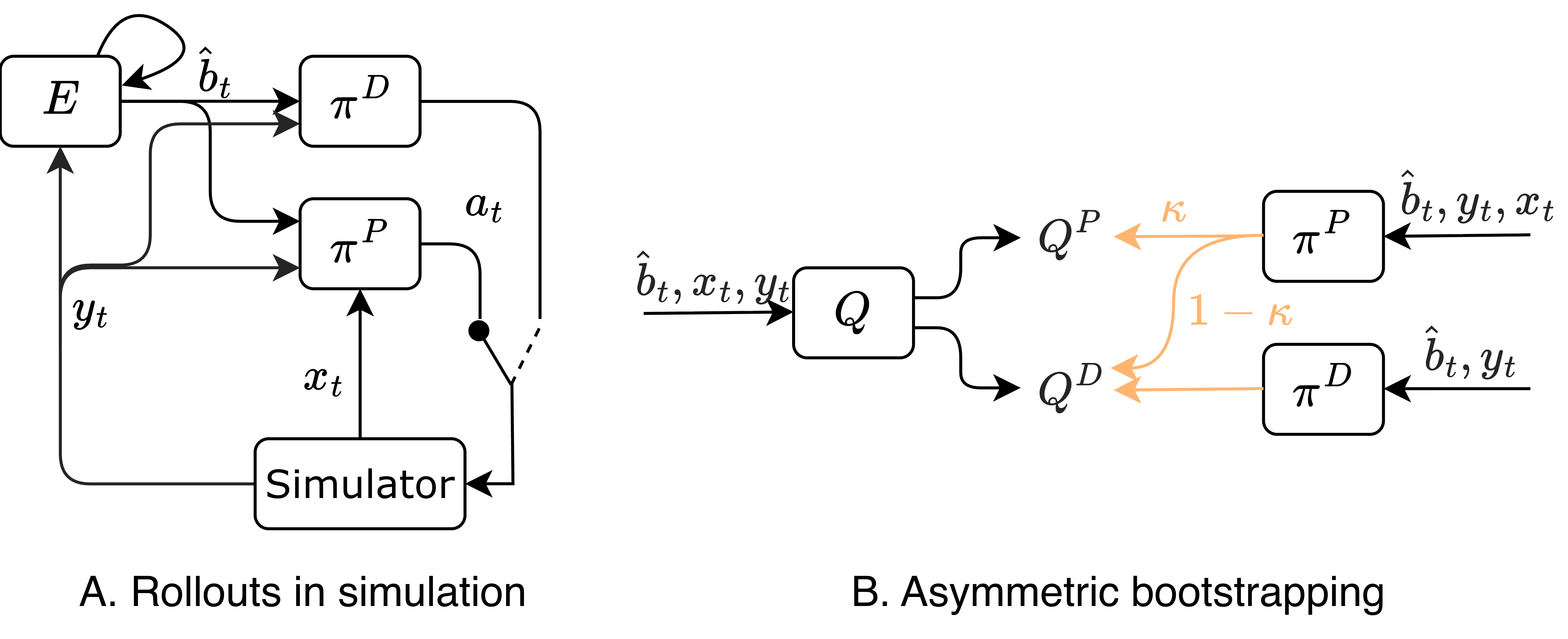}
    \caption{Disentangled tandem Q-learning with two concurrent policies: the \emph{deployable policy} $\pi^D$ and the \emph{privileged policy} $\pi^P$.
    \textbf{A:} Rollouts in simulation.
    The estimator $E_\psi$ recursively predicts the belief $\hat{b}_t$.
    The privileged policy $\pi^P$ additionally receives the ground-truth state $x_t$ from the simulator.
    A sampled behaviour mode switch decides which policy's action is executed per episode.
    \textbf{B:} Asymmetric bootstrapping.
    A single critic network trunk $Q_{\phi}$ disentangles the two value functions corresponding to $\pi^P$ and $\pi^D$ in separate heads $Q^P$ and $Q^D$, respectively.
    $\pi^D$ is trained to maximize $Q^D$ alone, whereas the privileged policy $\pi^P$ is trained to maximize an interpolation of the two heads~(\cref{eq:dtq-blend}).}
    \label{fig:dtq-diags}
\end{figure}

\subsection{Data Collection and Experience Sharing}
During data collection in the environment we sample a binary \textit{behaviour mode} $m \in \{0, 1\}$, deciding which policy to execute (\cref{fig:dtq-diags}A).
In our experiments, the mode is sampled i.i.d.\ per episode,
$m \sim \mathrm{Bernoulli}(p_{\mathrm{priv}})$ with $m=0$ for the deployable policy and $m=1$ for the privileged policy.
$p_{\mathrm{priv}} \in [0,1]$ is a hyperparameter controlling the fraction of episodes in which the privileged policy is used.
Both inputs $s^D$ and $s^P$ are recorded on every stored transition, entering a single replay buffer $\mathcal{D}$.
At training time this allows us to discard the behaviour mode and relabel each replayed sample using a training-time mask sampled i.i.d.\ per sampled transition, which selects the privileged mode with the same probability $p_{\mathrm{priv}}$.
This way, transitions collected by the privileged policy can be used to train the deployable policy, and vice versa, facilitating experience sharing between the two policies.

\subsection{Critic Objective}
DTQ builds on off-policy actor-critic methods~\parencite{haarnoja2018sac}, in which a critic $Q_{\phi}$ is trained to regress the bootstrapped target $\hat{G}_t$ via a regression loss $L$, and a policy network $\pi_{\theta}$ is trained by gradient ascent on $Q_{\phi}$.
The target is commonly evaluated using an exponential moving average (EMA) critic $\bar{Q}_{\bar\phi}$.
We train a single asymmetric critic~\parencite{baisero2022unbiased} $Q_\phi(s^D, s^P, a)$ conditioned on both inputs with two output heads $Q^P_\phi, Q^D_\phi$
disentangling the value functions of the two decision processes.
For a transition $(s^D_{t-1}, s^P_{t-1}, a_t, r_t, s^D_t, s^P_t)$ sampled from the replay buffer, the Bellman backup $\hat{G}_t$ is calculated by sampling a mode $k \in \{D, P\}$ and using the corresponding policy $\pi^k$ and
target head $\bar{Q}^{k}_{\bar\phi}$,
\begin{equation}
    \hat{G}_t = r_t + \gamma
        \bar{Q}^{k}_{\bar\phi}\big(s^D_{t}, s^P_{t}, a'\big),
    \quad a' \sim \pi^{k}\big(\cdot \mid s^D_{t}, s^P_{t}\big).
    \label{eq:dtq-backup}
\end{equation}
The critic is then trained to minimize the bootstrapped regression loss on the selected head $Q^{k}_\phi$, effectively learning two weight-shared value functions for the two decision processes (privileged and deployable) simultaneously:
\begin{equation}
    \mathcal{L}_Q(\phi) =
    \mathbb{E}_{\mathcal{D},\, k}
    \Big[\, L\big(Q^{k}_\phi(s^D_{t-1}, s^P_{t-1}, a_t), \hat{G}_t\big) \Big].
\end{equation}

\subsection{Actor Objective with Tandem Coupling}
Each policy $\pi^k$ is trained to maximize an asymmetric composition of the two critic heads (\cref{fig:dtq-diags}B),
\begin{align}
    \mathcal{L}_{\pi^D}(\theta) &=
    -\,\mathbb{E}\big[\, Q^D_\phi(s^D, s^P, a) \,\big],
    \label{eq:dtq-actorloss}\\
    \mathcal{L}_{\pi^P}(\theta) &=
    -\,\mathbb{E}\big[\, \kappa\, Q^P_\phi(s^D, s^P, a) \nonumber\\
    &\qquad\quad + (1-\kappa)\, Q^D_\phi(s^D, s^P, a) \,\big],
    \label{eq:dtq-blend}
\end{align}
where each expectation is taken over $(s^D, s^P) \sim \mathcal{D}$ and $a \sim \pi^{k}(\cdot \mid s^D, s^P)$ for the respective policy $k$.
The coefficient $\kappa \in [0,1]$ couples the behaviour of the privileged policy to the deployable policy by mixing value-objectives.
At $\kappa=1$, $\pi^P$ maximizes the full-horizon privileged MDP objective, which can be arbitrarily off-support for the deployed actor.
The case $\kappa=0$ corresponds to a one-step privileged objective, that is, using privileged information in the \emph{current} timestep, but optimizing for $Q^D$ thereafter.
Intermediate $\kappa$ soft-regularize the privileged behaviour towards the deployable one, keeping its generated experience relevant to the deployable learner (cf. the \emph{tandem effect}~\parencite{ostrovski2021difficulty}).
We use $\kappa = 0.5$ in our experiments.

Note that the objective of the deployed $\pi^D$ is deliberately left uncontaminated by the privileged path, which enters only through experience and weight sharing.
At evaluation time only $\pi^D$ is used, and the privileged policy is used purely as a means to improve training efficiency by driving exploration.

\subsection{Implementation}
We instantiate DTQ on top of soft actor-critic \parencite{haarnoja2018sac} with the backup \cref{eq:dtq-backup} and the actor losses~\cref{eq:dtq-actorloss,eq:dtq-blend} carrying the usual entropy terms, omitted above for clarity.
In our default configuration we let the two policies $\pi^D$ and $\pi^P$ share a single actor
network with parameters $\theta$ and realize the deployable mode by zero-masking the privileged input
$s^P \leftarrow 0$, so relabelling reduces to toggling that mask, and $\pi^D$ inherits representations built by privileged acting through weight sharing.
Further critic details are given in \cref{app:agent}.

\section{Tactile In-Hand Manipulation}
\label{sec:inhand}

This section states the problem studied in this paper and instantiates the methods of \cref{sec:approach,sec:fmdpf,sec:dtq} for purely tactile in-hand manipulation with the DLR-Hand~II.

\subsection{Problem Statement}
\label{sec:problem}

\vspace{2pt}\noindent\begingroup
\setlength{\fboxsep}{0pt}%
\setlength{\abovecaptionskip}{0pt}%
\let\footnotesize\normalsize %
\fbox{\begin{minipage}{\dimexpr\linewidth-2\fboxrule\relax}
    \hspace{3pt}%
    \begin{minipage}[c]{0.475\linewidth}
        \captionof{figure}{\textbf{Studied Task:}\\ Rotate the object in-hand to match a desired goal pose $g \in \mathrm{SE}(3)$, given no prior information about its initial pose $p_0$, using only the proprioceptive observations.}
        \label{fig:knob}
    \end{minipage}\hfill
    \begin{minipage}[c]{0.49\linewidth}
        \includegraphics[trim=53 57 74 140, clip, width=\linewidth]{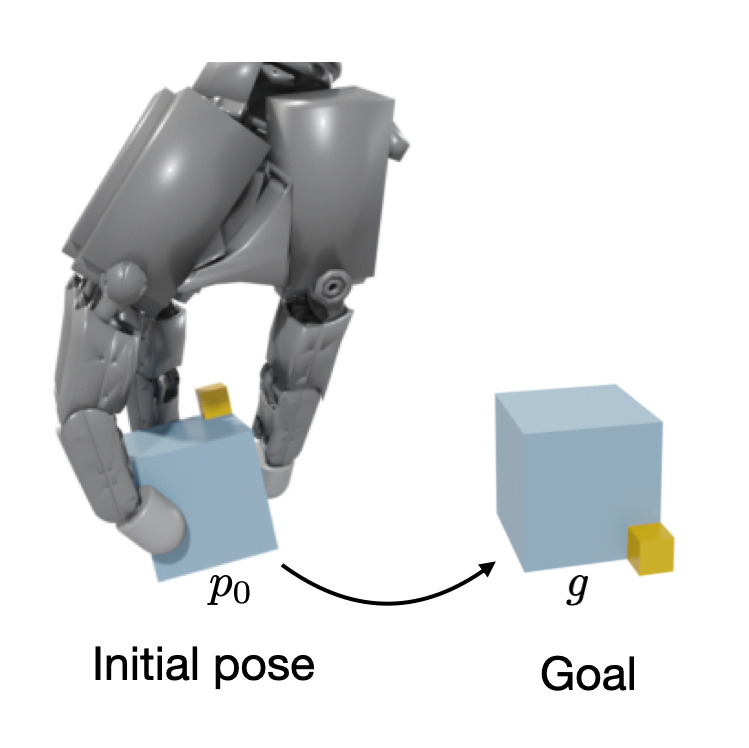}
    \end{minipage}\hspace*{3pt}\par
    \vspace{2pt}
\end{minipage}}%
\endgroup
\vspace{0.5\baselineskip}

We study the problem of goal-conditioned in-hand manipulation of a rigid object by a multi-fingered robotic hand with only joint-level sensing (\cref{fig:knob}, details in \cref{sec:inhand-setup}), without supporting surfaces and without prior information about the initial object pose.
The agent is given a goal object pose $g_t \in \mathrm{SE}(3)$, which it receives as an additional input.
We consider the episode successful if the object reaches the goal pose $g_t$ within a given tolerance and time limit.

The prior $b_0$ of the Bayes filter (\cref{eq:bayesfilter}) distinguishes the problem studied here from prior work on purely tactile reorientation, in which the initial object pose was known~\parencite{pitz2023modular, roestel2023ecrl}, i.e.\ $b_0$ was concentrated at the true pose.
Here, $b_0$ is only the distribution of feasible initial grasp configurations, under which the object pose is highly ambiguous (\cref{fig:pose-ambiguity}), so that the agent has to identify the object pose through manipulation before it can reach the goal.

\subsection{System Setup}
\label{sec:inhand-setup}

\suppressfloats[t]
\begin{figure}[t]
  \centering
  \includegraphics[width=.9\linewidth]{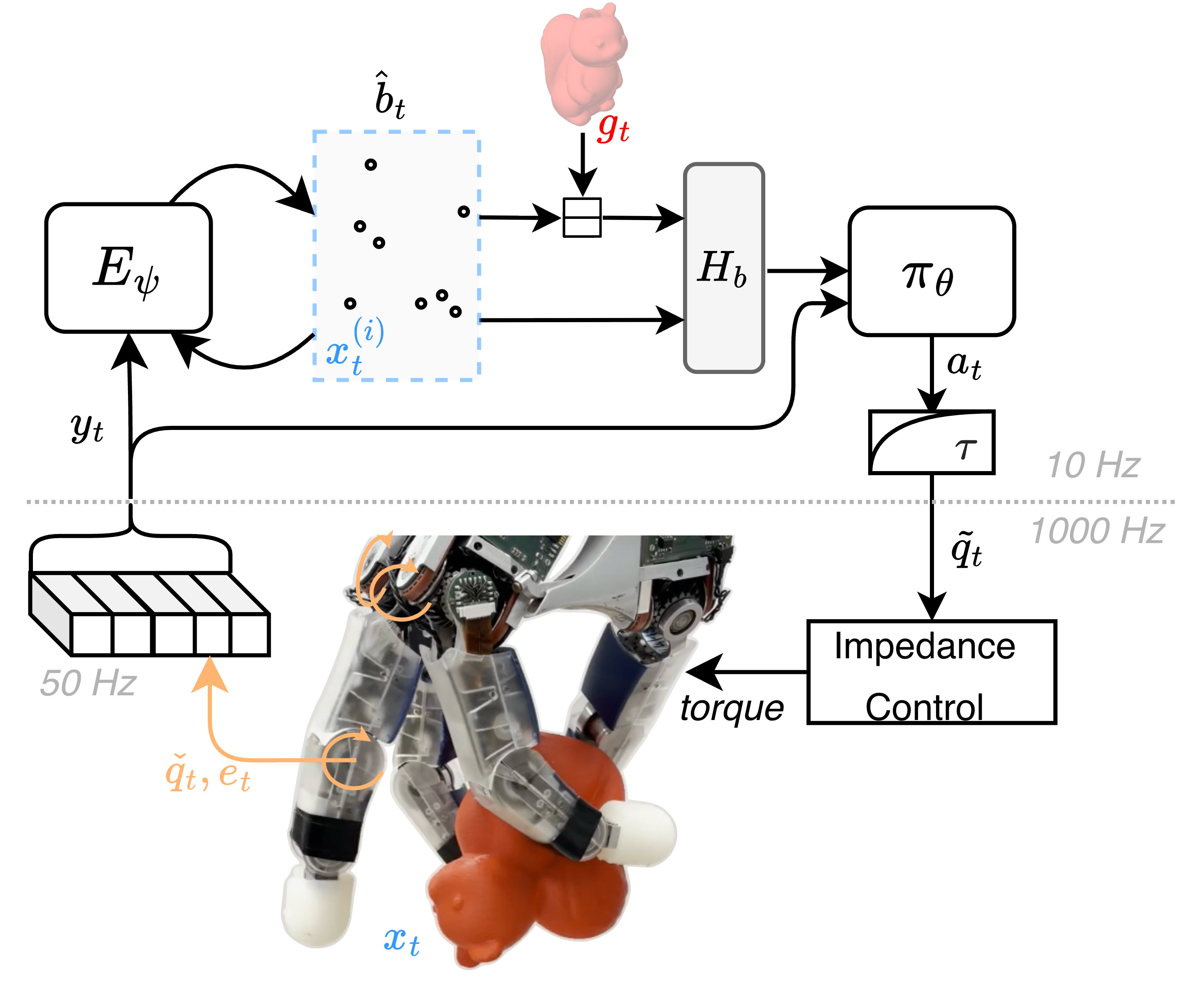}
  \caption{Overview of goal-conditioned in-hand manipulation with the DLR-Hand~II.
  Measured joint angles $\check{q}_t$ and control errors $e_t$ are stacked up to a window of \qty{0.1}{\second} and passed as observations $y_t$ to the estimator $E_{\psi}$ and the policy $\pi_{\theta}$.
  The policy takes in the belief encoding and current observations to produce an action $a_t$, which is low-pass filtered and interpreted as position targets for an underlying impedance controller calculating joint torques at \qty{1000}{\hertz}.}
  \label{fig:hand-setup}
\end{figure}

\begin{table}[t]
  \centering
  \caption{POMDP quantities for proprioceptive in-hand manipulation}
  \label{tab:instantiation}
  \begin{tabular}{@{}l>{\raggedright\arraybackslash}p{0.78\linewidth}@{}}
    \toprule
    State $x_t$ & $x_t = (q_t, \dot{q}_t, \tilde{q}_t, p_t, \dot{p}_t)$: joint angles and velocities $q_t, \dot{q}_t \in \mathbb{R}^{n_q}$, filtered target angles $\tilde{q}_t \in \mathbb{R}^{n_q}$, object pose $p_t \in \mathrm{SE}(3)$, object twist $\dot{p}_t \in \mathbb{R}^6$ \\
    \addlinespace[3pt]
    Action $a_t$ & commanded target joint angles $a_t \in \mathbb{R}^{n_q}$, low-pass filtered and tracked by the impedance controller \\
    \addlinespace[3pt]
    Observ. $y_t$ & stack of measured joint angles $\check{q}_t \in \mathbb{R}^{n_q}$ (noisy) and differences to the filtered targets $e_t = \tilde{q}_t - \check{q}_t$ \\
    \addlinespace[3pt]
    Goal $g_t$ & desired object pose $g_t \in \mathrm{SE}(3)$ \\
    \bottomrule
  \end{tabular}
\end{table}

Let $x_t \in \mathcal{X}$ denote the state of the hand-object system at time $t$.
\Cref{tab:instantiation} summarizes the state, action, observation and goal spaces.
The state includes the filtered target angles $\tilde{q}_t$ because, given the action $a_t$, the previous targets $\tilde{q}_{t-1}$ influence $\tilde{q}_t$ through the low-pass filter.
For the DLR-Hand~II~\parencite{butterfass2001dlrhand2} used in the experiments the number of actuated/measured joints is $n_q = 12$ (three actuated joints per finger) resulting in a total hand-object state (tangent) space dimension of $\dim\mathcal{X} = 48$.
In our setting, the action $a_t \in \mathbb{R}^{n_q}$ is interpreted as commanded target joint angles sent at a fixed rate of $f_a=\qty{10}{\hertz}$, which are low-pass filtered into the targets $\tilde{q}_t \in \mathbb{R}^{n_q}$ tracked by a low-level impedance controller at $f_c=\qty{1000}{\hertz}$~\parencite{sievers2022learning} (\cref{fig:hand-setup}).
The agent receives measurements $y_t \in \mathcal{Y}$ consisting of measured joint angles $\check{q}_t$ and their difference to the filtered targets $e_t = \tilde{q}_t - \check{q}_t$, stacked over 5 timesteps at $f_y=\qty{50}{\hertz}$, i.e.\ one agent timestep of \qty{0.1}{\second}.
Contacts can be implicitly detected through this joint-level impedance control: in the static case the position deviation $e_t$ is directly proportional to the applied torque, which in turn counteracts external torques, e.g.\ from contact.

\subsection{Task and Reward}
\label{sec:inhand-reward}
Each episode tasks the agent with manipulating the object in-hand towards a given goal
pose $g_t \in \mathrm{SE}(3)$. We train this behaviour by reinforcement learning with a reward
that combines dense goal-progress terms with regularization penalties.
Writing $\angle(\cdot,\cdot)$ for the geodesic angle in $\mathrm{SO}(3)$ and splitting a
pose into position $(\cdot)^{\mathrm{pos}}$ and orientation
$(\cdot)^{\mathrm{rot}}$ components, the per-step reward $r_t = r(x_{t-1}, x_t, a_t, g_t)$ used in the experiments in \cref{sec:experiments} is
\begin{equation}
    \label{eq:reward}
    \begin{aligned}
        r_t ={}& w_{\mathrm{rot}}\big[\angle(p^{\mathrm{rot}}_{t-1}, g_t^{\mathrm{rot}}) - \angle(p^{\mathrm{rot}}_{t}, g_t^{\mathrm{rot}})\big] \\
        {}+{}& w_{\mathrm{pos}}\big[\lVert p^{\mathrm{pos}}_{t-1} - g_t^{\mathrm{pos}}\rVert - \lVert p^{\mathrm{pos}}_{t} - g_t^{\mathrm{pos}}\rVert\big] \\
        {}-{}& w_{\mathrm{q}}\,\frac{1}{n_q}\big\lVert q_{t} - q^{\mathrm{ref}}\big\rVert^2
        - w_{\mathrm{smth}}\,\frac{1}{n_q}\big\lVert \tilde{q}_{t} - \tilde{q}_{t-1}\big\rVert_1
    \end{aligned}
\end{equation}
with weights $w_{\bullet} \ge 0$ setting the relative contributions of each term.
The progress terms credit the per-step reduction in the object's orientation and
position error to the goal. The regularization penalties keep the hand near a
nominal posture $q^{\mathrm{ref}}$, discouraging driving joints into their limits, and penalize large changes in the filtered targets, incentivizing smoother, more hardware-friendly finger motions.

During training, the weights $w_{\mathrm{rot}}$, $w_{\mathrm{pos}}$, $w_{\mathrm{q}}$ and
$w_{\mathrm{smth}}$ are sampled from a distribution over weightings at the start of each
episode and passed to the policy and critic as an additional input, akin to multi-objective reinforcement learning~\parencite{abels2019dynamic}. At evaluation, the nominal weights (\cref{app:agent}) are used.

During training, the goal is sampled uniformly from $g^{\mathrm{rot}}\in \mathrm{SO}(3)$ and $g^{\mathrm{pos}}\in [\qty{-4}{\centi\meter}, \qty{4}{\centi\meter}]^3$ within the hand.
The goal can be resampled within an episode once it is reached: in each step in which the object orientation is within the threshold $\angle(p^{\mathrm{rot}}_t, g_t^{\mathrm{rot}}) \leq \qty{0.4}{\radian}$ of the current goal, the goal is redrawn
with probability $p_{\mathrm{res}} = 0.1$ and retained otherwise.
Each goal has to be reached within a time limit of \qty{5}{\second}. A training episode is terminated if the current goal is not reached within this limit or the object is dropped, both counting as task failures, and otherwise ends at the maximum episode length of \qty{20}{\second}.

\subsection{Training in Simulation}
\label{sec:inhand-sim}

For the experiments presented in \cref{sec:experiments}, we employ the GPU-accelerated rigid-body simulator Newton~\parencite{newton2025} with the MuJoCo~Warp (MJWarp) solver backend~\parencite{mjwarp2025}.
We run $8192$ parallel instances (worlds) of the hand-object system on a single NVIDIA RTX PRO 6000 GPU.

Achieving reliable sim-to-real transfer is a particular challenge in the purely tactile regime, where modelling mismatches cannot easily be compensated by permanent absolute state feedback.
The simulated hand is modelled after the DLR-Hand~II based on CAD models and a system identification including kinematic calibration~\parencite{tenhumberg2023self} and joint dynamics.
To account for uncertain or unmodelled differences between simulation and real hardware, we apply extensive domain
randomization, where each world draws an independent set of physical and sensing parameters.
Randomization covers object scale and inertia, friction coefficients, torque calibration and limiting of the underlying impedance controller, joint limits, joint equality constraints, and motor inertia.
We also apply per-joint measurement and target noise, both as per-world bias and per-step i.i.d.\ Gaussian noise, and simulate the delays that network inference induces in the simulation control stack.
We found it important to take particular care in faithful simulation of contact between the hand and the object:
We apply targeted randomization of contact parameters (including stiffness and damping of contact constraints), as well as friction (lateral and torsional), also accounting for different contacting materials between upper finger links (hard plastic) and fingertips (silicone).

Episodes start from a pool of approx.\ $64$k pregenerated feasible grasps, obtained by closing the hand around a randomly initialized object without gravity and keeping the states that remain stable once gravity is enabled~\parencite{roestel2023ecrl}.
To rule out that the agent memorizes the hidden initial object state from the initial grasp, separate pools are used for training and evaluation.

\subsection{Joint Training Loop}
\label{sec:inhand-loop}
The FMDPF estimator $E_\psi$ is instantiated over the full state $x_t$ as described in \cref{tab:instantiation}, i.e.\ both hand and object state, and thus learns a generative distribution over the full system state, which we inspect in \cref{sec:experiments}.
In each environment step, the estimator is stepped based on the current observation $y_t$, producing belief $\hat{b}_t$, which is consumed by the policy and the asymmetric critic via the belief encoder $H_b$ (\cref{sec:approach-overview}). For goal-conditioning, each particle's object pose $p_t^{(i)}$ is concatenated with its difference to the goal pose, $p_t^{(i)} \boxminus g_t$ (\cref{fig:hand-setup}).
The policy then produces the next action $a_{t+1}$, passed back to the environment as control input.
Each such transition is stored together with the ground-truth state from simulation as $\left(y_t, \hat{b}_t, a_t, x_t, g_t, r_t\right)$ in a replay buffer with capacity $2^{22}$ in our experiments.

The policy is trained off-policy via DTQ (\cref{sec:dtq}) and the estimator dynamics and flow models are trained by the supervised objectives of \cref{sec:fmdpf} on replayed transitions sampled from this shared buffer.
Notably, all training objectives are based on single-step transitions, resulting in high GPU utilization and efficient training.
Sharing experience lets the estimator train on the state distribution induced by the current policy and trains the policy on beliefs produced by the estimator, implementing the ECRL scheme motivated in \cref{sec:approach}.

\subsection{Reinforcement Learning Recipe}
The actor and critic use SimbaV2-style architectures~\parencite{lee2025simbav2}, which normalize features and weights and add residual skip connections in order to keep high-capacity networks trainable under many updates and non-stationarity.
We combine this with training-time reward relabelling in the spirit of hindsight experience replay~\parencite{andrychowicz2017hindsight}: after sampling transitions from the buffer we sample a fresh goal $\tilde{g}_t$ for a certain fraction of samples inside a batch ($\frac{1}{3}$) and recompute the reward based on the stored system states $r_t = r(x_{t-1}, x_{t}, a_t, \tilde{g}_t)$.
In contrast to the high update-to-data regime for which SimbaV2 was originally proposed, we combine a small update-to-data ratio of $0.002$ (gradient updates per environment step) with a comparatively large batch size of $2048$ for actor and critic updates. Additionally, in each batch, we sample \qty{75}{\percent} of transitions uniformly from the buffer and \qty{25}{\percent} from the most recent $64$ environment steps (per world).
We found this recipe to result in fast wall-clock training times on GPU, where large batches give low-variance updates and parallel rollouts supply abundant near-on-policy experience, while being able to make use of off-policy data relabeling and exploration.
We refer to \cref{app:agent} for further implementation details and hyperparameter choices.

\section{Experiments}
\label{sec:experiments}

We use the agent architecture and in-hand manipulation task setup as introduced in the previous sections and aim to answer the following questions:
\begin{itemize}
    \item Can an agent learn to solve the task in simulation?
    \item How does the choice of estimator affect task performance and training efficiency?
    \item If the task is solved, can we get insights into the learned behaviour through the estimated belief $\hat{b}$?
    \item Does exposing the agent to a richer belief representation help in solving the task?
    \item How can privileged information be used effectively during training?
    \item Can the learned behaviours be transferred to the real world?
\end{itemize}

\subsection{Simulation Results}
\label{sec:results-sim}

\subsubsection{Evaluation Setup}
For the majority of results below, we consider manipulating the object shape shown in \cref{fig:knob}, consisting of a large cube (blue) with a small cube appendage attached off-axis (yellow), which we refer to as the \emph{two-cube} object.
We choose this shape deliberately because it
1) has \emph{no rotational symmetries}, such that a purely tactile agent can, in principle, uniquely identify the absolute object pose, and the task of rotating towards a desired rotation is well defined, but
2) is \emph{challenging} because its pose is not uniquely determined \emph{by most grasps}, and genuine manipulation of the object is needed to determine the pose (i.e.\ finding the appendage, see \cref{fig:dnpf-prior-posterior}).

Consistent with prior work, for evaluation we sample goal rotations from the octahedral group and run 8k evaluation episodes (one per training world).
Success rate is reported as the fraction of episodes in which the object rotation $p^{\mathrm{rot}}$ is brought to within \qty{0.4}{\radian} of the goal rotation at the final timestep $T=\qty{5}{\second}$. Dropping the object counts as failure.
For the training rollouts, we report the mean number of \emph{consecutive successes}, i.e.\ the number of goals reached in a row until a failure or the maximum episode length of \qty{20}{\second}.
Unless stated otherwise, baselines and ablations are single training runs evaluated after a fixed budget of \qty{24}{\hour}, details of the baselines are given in \cref{app:baselines}.

\subsubsection{Comparison to Baselines}
\begin{figure}[t]
    \centering
    \includegraphics[width=\linewidth]{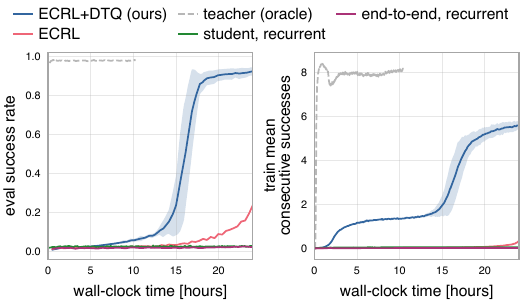}
    \caption{Performance over \qty{24}{\hour} of wall-clock training time for the compared methods.
    \textbf{Left:} evaluation success rate.
    \textbf{Right:} mean consecutive successes during training.
    For ECRL+DTQ we show mean and shaded standard deviation over four independent training runs.}
    \label{fig:goal-rot-success}
\end{figure}

\begin{table}[t]
    \centering
    \caption{Goal-rotation performance after \qty{24}{\hour} of training}
    \label{tab:eval-summary-goal-rot}
    \setlength{\tabcolsep}{4pt}
\begin{tabular}{lccc}
    \toprule
    method & \begin{tabular}[c]{@{}c@{}}eval\\success rate\end{tabular} & \begin{tabular}[c]{@{}c@{}}eval\\return\end{tabular} & \begin{tabular}[c]{@{}c@{}}train consec.\\successes\end{tabular} \\
    \midrule
    ECRL+DTQ (ours) & $0.922 \pm 0.021$ & $1.94 \pm 0.07$ & $5.57 \pm 0.22$ \\
    ECRL & $0.195$ & $0.35$ & $0.24$ \\
    student, recurrent & $0.030$ & $-0.16$ & $0.06$ \\
    end-to-end, recurrent & $0.024$ & $-0.02$ & $0.03$ \\
    \midrule
    \textcolor{referencegrey}{teacher (oracle)} & \textcolor{referencegrey}{$0.980$} & \textcolor{referencegrey}{$2.11$} & \textcolor{referencegrey}{$8.05$} \\
    \bottomrule
\end{tabular}

    \tablenote{ECRL+DTQ: mean and standard deviation over four independent training runs. Teacher (oracle) evaluated after saturation at \qty{10}{\hour} of training.}
\end{table}

We find that our method proposed in~\cref{sec:approach,sec:fmdpf,sec:dtq,sec:inhand} (denoted as \textbf{ECRL+DTQ}) consistently learns the task in simulation, reaching a success rate of \qty{92}{\percent}.
Training curves in~\cref{fig:goal-rot-success} and final performance metrics after \qty{24}{\hour} of training in~\cref{tab:eval-summary-goal-rot} show that it substantially outperforms the alternative methods:
The \textbf{teacher (oracle)} policy has access to ground-truth state, resulting in the strongest performance.
However, distilling the teacher into a recurrent \textbf{student} from proprioceptive input results in \emph{trivially low performance}, consistent with our hypothesis that privileged and partially observing decision processes are fundamentally different for the studied task.
Learning the task \textbf{end-to-end} with a recurrent policy was also not successful: its success rate stayed flat over the whole training run (\cref{fig:goal-rot-success}).
Estimator-coupled training without DTQ (\textbf{ECRL}) yields significantly slower training progress, with a \qty{20}{\percent} success rate after \qty{24}{\hour}, reaching similar final performance to our base method only when trained for about twice as long.

\subsubsection{Estimator Comparison}
\label{sec:results-estimators}
To assess the choice of estimator, we compare performance and efficiency of the FMDPF estimator to the following baselines:
\textbf{DnPF}~\parencite{roestel2026denoising} denotes the diffusion-based predecessor of the FMDPF, where we here use the same networks, dynamics model and training setup as the FMDPF, so that only the denoiser objective and the filter update differ.
\textbf{Transformer-FM} and \textbf{GRU-FM} process the sequence of observations and actions up to a window size of $H=64$ steps in a Transformer~\parencite{vaswani2017attention} backbone or a recurrent network (GRU)~\parencite{cho2014learning}, respectively.
To allow prediction of multimodal beliefs in each timestep, we train a flow head conditioned on the backbone's latent state, trained jointly with the backbone from the flow-matching loss~\cref{eq:fm-loss}, using the same flow head architecture and flow-matching hyperparameters as in the FMDPF.
\textbf{DPF} denotes the differentiable particle filter, where we use the variant proposed in \textcite{roestel2022stateestimator} with observation-informed proposals and on-manifold particle updates, trained by rolling out the filter end-to-end with $N=20$ particles on sequences of length $64$ to maximize the energy score~\parencite{gneiting2007scoring}.
As extensive hyperparameter tuning per method would be infeasible (one training run takes a full day), for the purposes of comparisons we largely reuse hyperparameters from the main method (except for the DnPF, whose inference settings were tuned cheaply offline, see \cref{app:fmdpf}),
and set hidden dimensions such that total parameter counts are comparable between the FMDPF (68M), Transformer-FM (55M), GRU-FM (44M) and DPF (16M).

\begin{table}[t]
    \centering
    \caption{Estimator comparison after \qty{24}{\hour} of training}
    \label{tab:estimators-goal-rot}
    \setlength{\tabcolsep}{2pt}
\footnotesize
\begin{tabular}{@{}lccccc@{}}
    \toprule
    estimator & \begin{tabular}[c]{@{}c@{}}eval\\success rate\end{tabular} & \begin{tabular}[c]{@{}c@{}}train consec.\\successes\end{tabular} & \begin{tabular}[c]{@{}c@{}}eval rot.\\RMSE [rad]\end{tabular} & \begin{tabular}[c]{@{}c@{}}updates\\/ s\end{tabular} & \begin{tabular}[c]{@{}c@{}}memory\\{}[GiB]\end{tabular} \\
    \midrule
    FMDPF (ours) & $0.922{\pm}0.021$ & $5.57{\pm}0.22$ & $1.34{\pm}0.04$ & $42.7$ & $1.6$ \\
    \midrule
    DnPF & $0.919$ & $4.39$ & $1.32$ & -- & -- \\
    GRU-FM & $0.187$ & $4.97$ & $2.22$ & $9.8$ & $8.9$ \\
    Transformer-FM & $0.396$ & $4.42$ & $2.02$ & $9.2$ & $12.9$ \\
    DPF & $0.021$ & $1.23$ & $2.30$ & $0.6$ & $68.1$ \\
    \bottomrule
\end{tabular}

    \tablenote{FMDPF: mean and standard deviation over four independent training runs. All other rows are single runs. Updates per second and peak memory are measured for training at batch size $512$ on an RTX PRO 6000, with sequence length $H=64$ for all estimators trained on sequences.}
\end{table}

\begin{figure}[t]
    \centering
    \includegraphics[width=\linewidth]{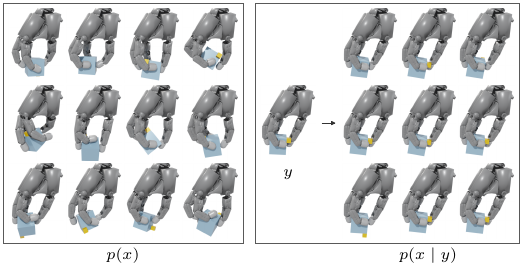}
    \caption{Samples from the learned FMDPF flow model, rendered as full hand-object states.
    \textbf{Left:} samples from the unconditional prior $p(x)$, covering diverse grasp and object configurations as they would occur in training.
    \textbf{Right:} samples from the observation posterior $p(x \mid y)$, conditioned on a given measurement $y$, producing states consistent with that measurement.
    Note that the joint positions are highly constrained by the measurement, whereas the object rotation is still ambiguous.}
    \label{fig:dnpf-prior-posterior}
\end{figure}
\begin{figure*}[t]
    \centering
    \begin{minipage}[c]{0.75\textwidth}
        \centering
        \includegraphics[width=\linewidth]{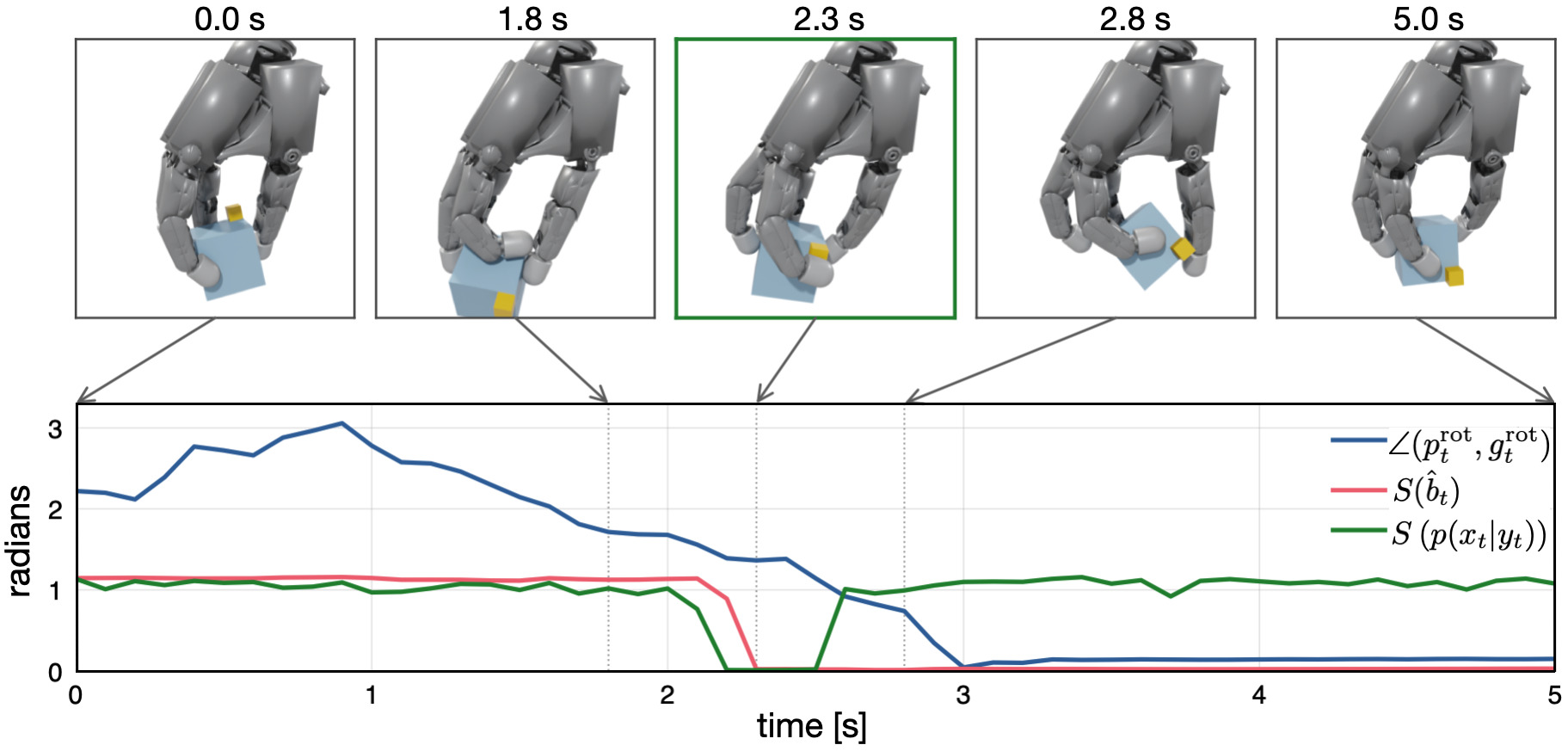}
    \end{minipage}\hfill
    \begin{minipage}[c]{0.235\textwidth}
        \caption{Analysis of manipulation behaviour on an example rollout.
        Starting from an unknown initial object pose ($t=\qty{0}{\second}$), the agent reorients the object such that the pose matches the desired goal in the final frame ($t=\qty{5}{\second}$).
        \textbf{Top:} simulation rendering of the rollout at selected timesteps.
        \textbf{Bottom:} distance to goal $\angle(p^{\mathrm{rot}}_t, g^{\mathrm{rot}}_t)$, particle spread of the filtered belief $S(\hat{b}_t)$ and spread of samples from the flow's single-observation posterior $S(p(x_t \mid y_t))$.}
        \label{fig:single-world}
    \end{minipage}
\end{figure*}

We keep the policy and training setup described in \cref{sec:inhand-loop} fixed (ECRL+DTQ, $N=20$ particles) and change only the estimator architecture.
\Cref{tab:estimators-goal-rot} reports the resulting task performance, both under evaluation and in the training rollouts, and the estimation error of the respective estimators.
Note that this evaluation couples the estimation error achievable with the task performance, as the object rotation only becomes observable when the policy learns to disambiguate state through manipulation.
The two denoising-based filters, FMDPF and DnPF, are the only estimators with which the task is learned within \qty{24}{\hour} of training time, visible both in evaluation success rate and RMSE of the predicted object rotation.
With tuned inference hyperparameters, DnPF performs similarly to the FMDPF on this task. However, we find that DnPF is much more sensitive to inference hyperparameters, in particular to the threshold of its likelihood constraint, and we find that FMDPF requires no such tuning (see \cref{app:fmdpf} for details).
For the Transformer-FM and GRU-FM baselines we find that they tend to overfit to the training regime: while performance on the initial hand-object configurations seen during training is high, this performance does not transfer to a held-out set of conditions used for evaluation.
We observed no such overfitting for the FMDPF estimator, showing the advantages of the sequence-agnostic training.
When trained beyond the \qty{24}{\hour} budget of \cref{tab:estimators-goal-rot}, the Transformer-FM baseline also learns the task, but needs about twice the wall-clock training time of the FMDPF to reach a comparable evaluation success rate.
Even then, it lacks the interpretable structure of the FMDPF: its memory is a latent vector and it has no separate dynamics and observation models, so neither the single-observation posterior analysed in \cref{fig:single-world,fig:combined-metrics} nor the initialization with prior information in \cref{fig:gt-init} is available.

FMDPF also achieves several times higher training throughput and lower memory usage than the baselines trained on sequences due to its single-step training objectives~(\cref{tab:estimators-goal-rot}).
DPF is the slowest method to train in the comparison, as it requires recurrent rollouts and backpropagation through time per particle.

\subsubsection{Ablations}
\label{sec:results-ablations}
\begin{table}[t]
    \centering
    \caption{Ablations after \qty{24}{\hour} of training}
    \label{tab:ablations-goal-rot}
    \begin{tabular}{lcc}
    \toprule
     & \begin{tabular}[c]{@{}c@{}}eval\\success rate\end{tabular} & \begin{tabular}[c]{@{}c@{}}eval\\return\end{tabular} \\
    \midrule
    base & $0.922 \pm 0.021$ & $1.94 \pm 0.07$ \\
    \midrule
    w/o attention encoder & $0.887$ & $1.84$ \\
    $N=5$ particles & $0.925$ & $1.95$ \\
    $N=1$ particle & $0.021$ & $-0.27$ \\
    w/o hyperspherical normalization & $0.044$ & $0.12$ \\
    w/o goal relabelling & $0.087$ & $-0.05$ \\
    \bottomrule
\end{tabular}

    \tablenote{Base method ($N=20$ particles): mean and standard deviation over four independent training runs.}
\end{table}
We assess the impact of different design decisions regarding agent architecture, training recipe and task setup in~\cref{tab:ablations-goal-rot}.
Replacing the attention-based belief encoder from~\cref{sec:approach} with a mean-pooling of latent features slightly lowers the success rate.
With a single particle ($N=1$) the task is not learned, whereas using $N=5$ has no measurable impact on the given task, indicating that a few state hypotheses suffice, and a denser representation of the full posterior is not needed for this task.
Without hyperspherical normalization~\parencite{lee2025simbav2} or goal reward relabelling, the task is not learned within the budget.
Regarding the DTQ coupling coefficient (\cref{eq:dtq-blend}), agents trained with $\kappa \in \{0, 0.5, 1\}$ all learned the task for the two-cube object with similar performance, showing that the method is robust to this hyperparameter choice.

\subsubsection{Analysing State Estimator Consistency}
As the FMDPF learns a generative model over the full hand-object space $\mathcal{X}$, we can directly inspect samples from the learned data manifolds:
in \cref{fig:dnpf-prior-posterior} we render samples from the learned flow both as state marginal $p(x)$ (obtained via dropping the conditioning) and observation posterior $p(x \mid y)$.
We observe that samples are both diverse and generally consistent in terms of non-penetration of hand-object poses, indicating that the model implicitly learned the manifold of physically feasible hand-object configurations.

\subsubsection{Analysing Policy Behaviour}
To get an insight into \emph{how} the agent achieves the task, we analyse an example rollout in~\cref{fig:single-world}.
As a measure of the estimator's uncertainty about the object orientation, we consider the \emph{spread} of a distribution $b$ over states, defined as half the expected geodesic distance between the object rotations of two independent samples,
\begin{equation}
    \label{eq:particle-spread}
    S(b) = \frac{1}{2}\,\mathbb{E}_{x,x' \sim b}\Big[\angle\big(p^{\mathrm{rot}}, p'^{\mathrm{rot}}\big)\Big],
\end{equation}
where $p^{\mathrm{rot}}$ and $p'^{\mathrm{rot}}$ denote the object rotations of the samples $x$ and $x'$.
In~\cref{fig:single-world} we evaluate $S$ both on the particles of the belief $S(\hat{b}_t)$ and on samples drawn from the single-observation posterior $S(p(x_t \mid y_t))$.

The belief begins uncertain at $t=0$ as the grasp is consistent with several initial poses, with a spread close to the value expected for uniformly distributed rotations, $S \approx \qty{1.1}{\radian}$.
At about \qty{2.3}{\second} we observe a sudden drop in both the single-observation and filtered particle spreads, coincident with a configuration where the forefinger presses against the yellow appendage.
After this ``identifying touch'', belief particles stay collapsed to the true object pose for the rest of the episode.
On the other hand, $S(p(x_t \mid y_t))$ increases again after the identifying touch, indicating that the following hand-object configurations did not make the object rotation observable again.

\subsubsection{Effect of Belief on Behaviour}
\begin{figure*}[t]
    \centering
    \begin{minipage}[t]{0.69\textwidth}
        \centering
        \includegraphics[width=\linewidth]{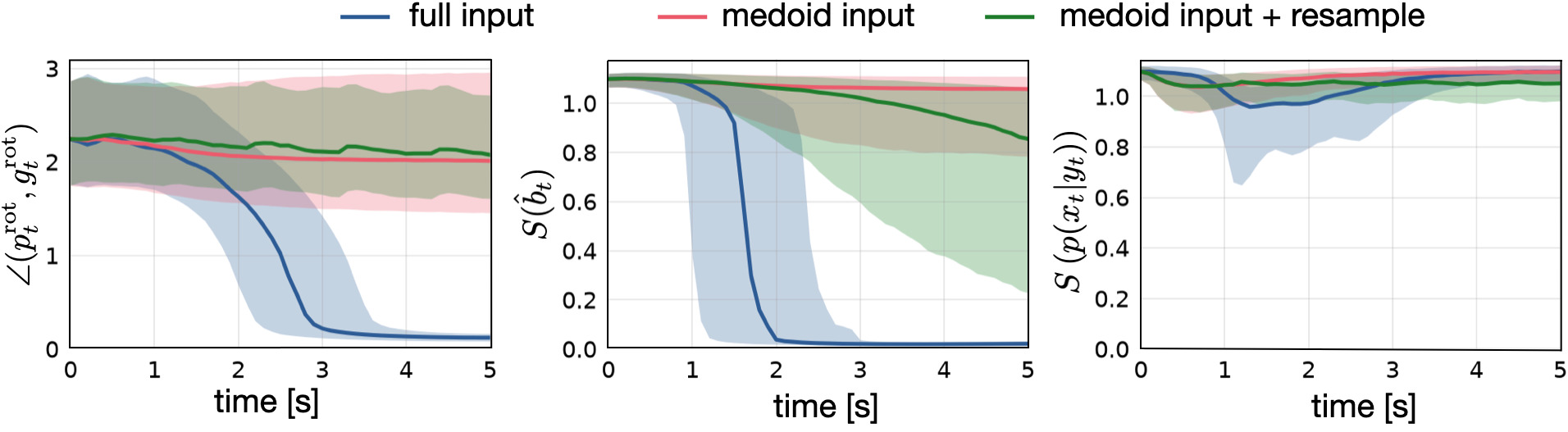}
        \caption{Effect of the particle input passed to the policy, aggregated over approx.\ 8k evaluation rollouts (median and shaded interquartile range bands), showing, from left to right, angle to the goal rotation $\angle(p^{\mathrm{rot}}_t, g^{\mathrm{rot}}_t)$, belief spread $S(\hat{b}_t)$ and observation posterior spread $S(p(x_t \mid y_t))$.
        \textbf{full input} encodes the full particle set using the attention-based belief encoder~(\cref{sec:approach-overview}).
        \textbf{medoid input} selects the particle with the medoid rotation.
        \textbf{medoid input + resample} additionally resamples the goal every \qty{1}{\second}.}
        \label{fig:combined-metrics}
    \end{minipage}\hfill
    \begin{minipage}[t]{0.27\textwidth}
        \centering
        \includegraphics[width=0.815\linewidth]{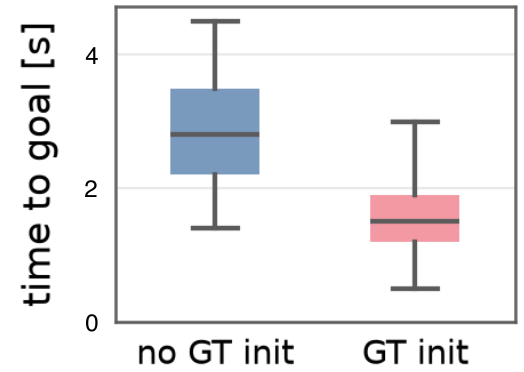}
        \caption{Composability with prior information:
            distribution of the time until the goal orientation is reached, comparing no-prior initialization against initializing the particles with the ground-truth object rotation, for the same agent.}
        \label{fig:gt-init}
    \end{minipage}
\end{figure*}

To further understand the influence of the belief input $\hat{b}_t$ on the manipulation behaviour, we ablate the particle-level interface given the same estimator and policy in~\cref{fig:combined-metrics}:
we compare the full-particle-input policy (our default configuration) with a variant that passes only the particle with the medoid object rotation to the policy, where we duplicate the particle across $N$ slots before belief encoding.

As expected with medoid input, we observe that the policy rotates the object towards a direction which would be consistent with the goal, and holds the object in that configuration thereafter.
However, as the medoid seldom corresponds to the true rotation in this case, it results in a correspondingly low success rate.
Interestingly, the underlying particle set before per-step medoid selection does not collapse towards the ground truth as it does when the same policy receives the full particle set.
This is consistent with the spread of the single-observation posterior, indicating that the full-particle-input policy more frequently encounters observations that allow disambiguating the object rotation through contact.

To test whether this is just a consequence of the medoid-input policy manipulating for less time, we also include a second medoid-input variant in which the goal is additionally resampled every \qty{1}{\second}, leading the policy to manipulate the object throughout the episode rather than stopping at the anticipated goal.
While this leads to slightly more episodes with collapsing particles, it does not reach the success rate or the degree of particle collapse of the full-particle-input baseline, indicating that the policy with full-particle input induces a state visitation distribution that is more amenable to resolving state ambiguity.
We therefore conclude that the policy does behave differently based on the dispersion of the particle set input: actively seeking disambiguating configurations when the belief is uncertain and confidently rotating towards the goal when certain.

\subsubsection{Composability with Prior Information}
As noted in~\cref{sec:fmdpf}, the explicit particle belief makes it possible to initialize the agent with prior information.
While the experiments considered so far do not make use of this, in~\cref{fig:gt-init} we compare the time taken to reach the goal when initializing the belief with the ground-truth object rotation against no-prior initialization.
The same agent completes the task substantially faster when given the initial object rotation, presumably because it can skip the active estimation phase analysed above.
Note that the agent was \emph{not trained} with ground-truth-initialized beliefs, yet benefits from this information at test time, and that composing the estimate with external information after training is a property of the FMDPF estimator that would be lost with generic sequence models such as recurrent neural networks or Transformers.

\begin{figure*}[t]
    \centering
    \includegraphics[width=0.83\textwidth]{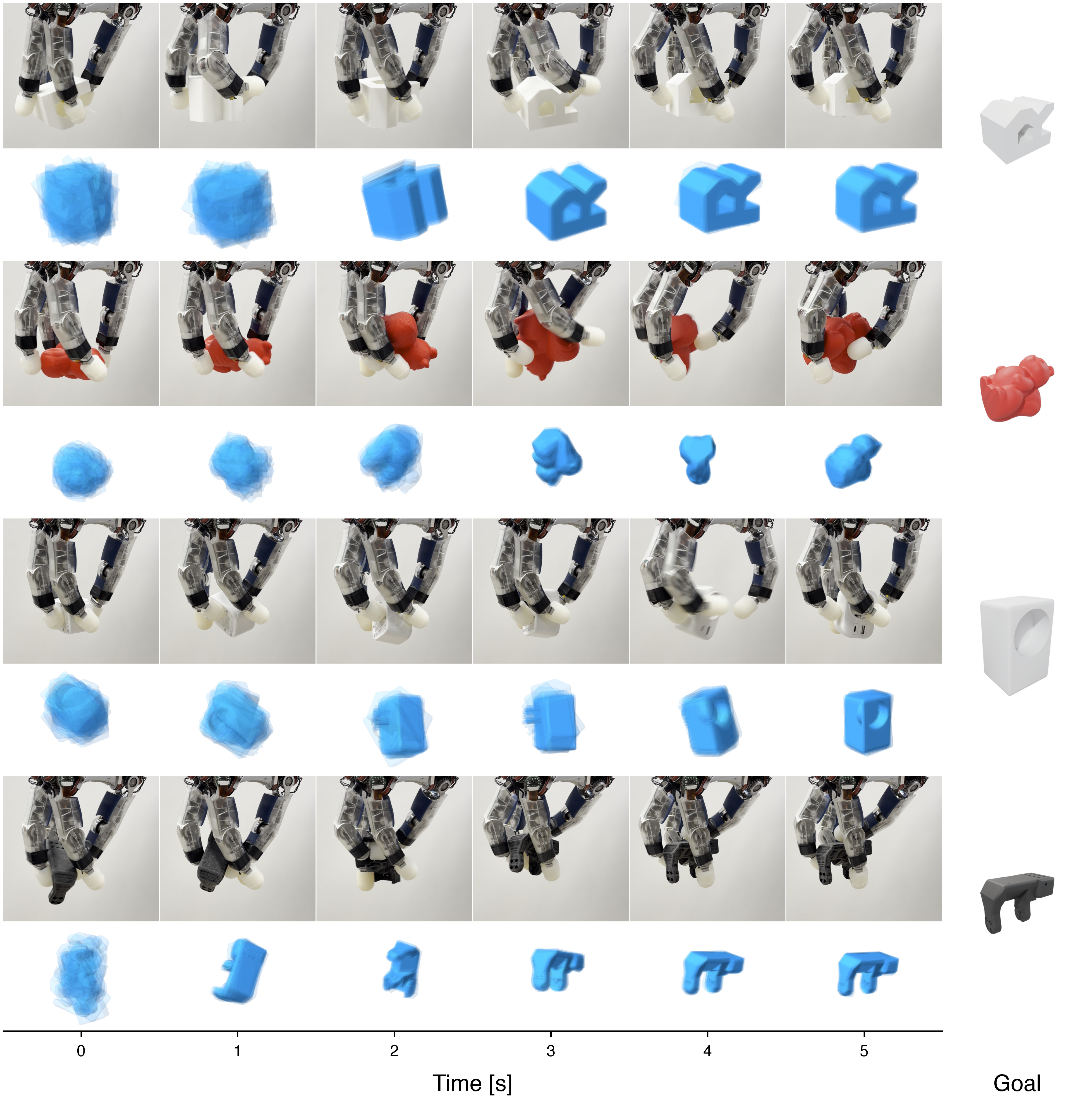}
    \caption{Real-world rollouts and estimated particle distributions for four different objects.
    From top to bottom: \textsc{R}-shape, squirrel, travel adapter, so101-part~\parencite{so101}.
    Starting from an initially unknown object pose, particles (blue) collapse towards the true pose within the first seconds of manipulation.
    After \qty{5}{\second} of manipulation, the goal orientation (visualized on the right) is reached successfully.}
    \label{fig:filmstrips}
\end{figure*}

\subsection{Real-World Validation}
\label{sec:results-real}

\begin{figure}[t]
    \centering
    \includegraphics[width=0.8\linewidth]{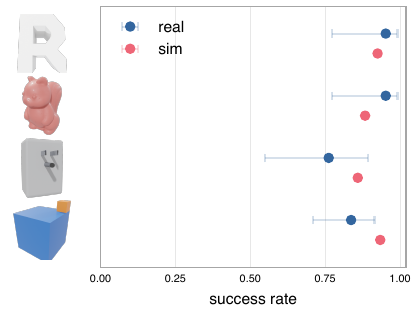}
    \caption{Success rates for different objects on the real hand and in simulation.
    From top to bottom: \textsc{R}-shape, squirrel, travel adapter, two-cube object.
    Error bars show \qty{95}{\percent} Wilson confidence intervals given trial counts.}
    \label{fig:sim-real-success}
\end{figure}

We show that the policies, learned entirely in simulation, can be transferred zero-shot to the real DLR-Hand~II hardware.
\Cref{fig:filmstrips} shows real-world rollouts alongside the estimated particle beliefs for a range of challenging, non-convex objects.
For each object, we test a combination of randomly chosen initial object poses (unknown to the agent) and goal rotations within the octahedral group.
For the experiments here we trained a separate agent for each object, although we expect that training a single shape-conditioned agent is feasible, similar to prior work~\parencite{pitz2024shape}.

We evaluate real-world success rates for four objects (\textsc{R}-shape, squirrel, travel adapter and two-cube object, $112$ trials in total), summarized in~\cref{fig:sim-real-success}.
For these evaluations we set a larger timeout of \qty{10}{\second} in simulation and impose no hard timeout in real experiments.
The best success rates are observed with the 3D-printed \emph{squirrel} and \emph{R} shapes with \qty{95}{\percent} each.
The \emph{travel adapter} shows the lowest success rate (\qty{76}{\percent}), which we attribute to its relatively small geometric details.

In general, we observe that the true state is not always captured by a particle in the estimated belief.
This is expected, as the large continuous state space of the hand-object system can hardly be covered by the small number of particles:
for example, in most grasp configurations the two-cube object admits 24 consistent orientations (cube symmetries, only distinguishable through the appendage), which is already more than the $N=20$ particles used in the experiments.
Nonetheless, we observe that the learned behaviours are largely robust to this, likely because 1) the policy was exposed to such cases during joint training and 2) if an identifying contact is eventually made, particles are transported towards the consistent poses by the flow model, underlining the effectiveness of the FMDPF estimator in high-dimensional spaces.

\section{Conclusion}
\label{sec:conclusion}

This paper addresses the problem of purely tactile, goal-conditioned in-hand manipulation, reorienting objects to a desired pose, without any prior information about the initial object pose.
In simulation, agents trained with the proposed method consistently learn the task~(\cref{tab:eval-summary-goal-rot}), where teacher-student distillation fails and an end-to-end recurrent policy shows no learning progress. Sharing privileged off-policy experience via DTQ substantially accelerates training~(\cref{fig:goal-rot-success}).
Among the compared estimators, only the denoising-based filters lead to the task being learned within the training budget~(\cref{tab:estimators-goal-rot}).
Given the full particle set, the policy actively seeks disambiguating contacts while the belief is uncertain, a behaviour that is lost with a point-estimate input and that the explicit belief makes visible~(\cref{fig:single-world,fig:combined-metrics}).
The learned agents transfer zero-shot to the real hand, with success rates between \qty{76}{\percent} and \qty{95}{\percent} across the evaluated objects~(\cref{fig:sim-real-success}).

A key observation of this work is that acting under the assumption of perfect state information (e.g.\ in a simulator) results in policies that cannot be transferred to the partially observable task.
This observation can be condensed into an insight that is well known in theory but often overlooked in robot learning: optimal behaviour depends on the information available.
This insight also gives a valuable perspective on what sensor modalities are needed for a given task.
Specific tasks, like fine manipulation of small objects, likely will need the integration of high-resolution tactile skin.
However, this work shows that, even with sparse information from joint-level sensing, highly dexterous tasks can be achieved by compensating for the lack of information with \emph{information-aware} control policies.

One constraint of the explicit separation of state estimation and control stems from the need to define the state in the first place.
Doing so is straightforward for most simulated tasks, where the state vector can be read directly from the simulator, but difficult for systems with a varying or unknown number of degrees of freedom, for example deformable objects or fluids.
Further limitations of the present study are that the object geometry is assumed to be known and that a separate agent is trained for each object, which can be addressed in the future by conditioning the estimator and the policy on a shape encoding~\parencite{pitz2024shape}.
Beyond this, the most immediate direction is scaling the introduced pipeline by extending the task distribution, the coverage of manipulated objects, and the set of sensor modalities.

\appendices
\crefalias{section}{appendix} %
\section{Agent Training Details}
\label{app:agent}
\subsubsection*{Belief Encoder}
The belief encoder $H_b$ maps the particle set $\hat{b}_t = \{x_t^{(i)}\}_{i=1}^N$ to a fixed-size feature and is invariant to the order of the particles.
Each particle is embedded by a shared MLP of hidden size $64$, followed by multi-head self-attention across particles~\parencite{vaswani2017attention, lee2019set} and a residual MLP block.
The resulting per-particle features are mean-pooled.

\subsubsection*{Networks and Optimization}
For critic and actor networks we employ hyperspherical normalization of weights and activations following SimbaV2~\parencite{lee2025simbav2}, with four and two residual blocks, respectively, each with hidden dimension $512$ and $4\times$ inverted bottlenecks.
All network inputs are z-normalized with running statistics during training.
We use Adam with constant learning rate $10^{-4}$. Instead of the learning rate schedule of SimbaV2, we maintain a \emph{slow} actor, i.e.\ an exponential moving average of the policy weights, which is used for deployment, evaluation and in the bootstrap targets (\cref{eq:dtq-backup}).
The noisy online actor is used for exploration and training.

Each critic head is a clipped double critic~\parencite{fujimoto2018td3}
trained by distributional cross-entropy regression on a two-hot symlog encoding~\parencite{hafner2023mastering}.
Before mixing the two heads in \cref{eq:dtq-blend}, they are rescaled to a common range by a detached running estimate of their interquantile ranges.

\subsubsection*{Exploration and DTQ}
Actions are sampled from the tanh-squashed Gaussian SAC policy with the entropy coefficient adapted online~\parencite{haarnoja2018sacapps} against a target entropy of $-0.5\cdot|\mathcal{A}|$.
We additionally use time-correlated pink noise~\parencite{eberhard2023pink} and $\epsilon$-greedy exploration, sampling uniform actions with probability $p_{\epsilon}=0.05$ per timestep.
All exploration mechanisms are disabled during deployment.
We set the privileged probability to $p_{\mathrm{priv}}=0.2$ (for both the rollouts and the training-time mask) and the coupling coefficient to $\kappa=0.5$.
For the policies compared in \cref{sec:results-real} we additionally fine-tune with increased DR ranges, $p_{\mathrm{priv}}=0$ and a larger time limit per goal of \qty{10}{\second} instead of \qty{5}{\second}.

\subsubsection*{Reward Weights}
The reward weights (\cref{eq:reward}) are products $w_{\bullet}\, = \bar{w}_{\bullet}\cdot c_{\bullet}$ of fixed coefficients $\bar{w}_{\mathrm{rot}} = 1.0$, $\bar{w}_{\mathrm{pos}} = 10.0$, $\bar{w}_{\mathrm{q}} = 0.1$, $\bar{w}_{\mathrm{smth}} = 0.01$ and factors $c_{\bullet}$.
During training, each factor is sampled independently from $[0, 2]$ at the start of every episode and passed to the policy and critic in a Fourier feature encoding. For evaluation, we set each factor to $1$.
Training without reward-weight conditioning makes no significant difference to the final performance (success rate $0.942$, compared to $0.922 \pm 0.021$ for the base method in \cref{tab:ablations-goal-rot}), but the conditioning allows control over the behavior at deployment: For example, for $c_{\mathrm{pos}} = 0$, $1$ and $2$, the median final distance to the goal position is about \qty{4.3}{\centi\meter}, \qty{1.8}{\centi\meter} and \qty{1.3}{\centi\meter}, respectively.

\section{Baseline Details}
\label{app:baselines}
Unless stated otherwise, the baselines in \cref{tab:eval-summary-goal-rot} use the same SAC-based off-policy algorithm, SimbaV2 architectures and hyperparameters as the main method (\cref{app:agent}).

\textbf{Teacher (oracle)} receives the ground-truth state $x_t$ in place of the belief, both during training and evaluation, and is trained without an estimator.

\textbf{ECRL} is the main method without the privileged policy, i.e.\ $p_{\mathrm{priv}}=0$ and a single critic head. The asymmetric critic, which receives the ground-truth state, is kept.

\textbf{Student, recurrent} is a recurrent policy acting on $y_t$ and the goal alone, distilled from the teacher in an online, DAgger-style~\parencite{ross2011dagger} scheme: it is rolled out with additive Gaussian exploration noise of standard deviation $0.3$ and regresses the teacher's actions in the visited states with a mean squared error loss.

\textbf{End-to-end, recurrent} is a recurrent policy trained from scratch by SAC from $y_t$ and the goal, where a LSTM encoder with one layer and hidden size $128$ precedes both the actor and the critic networks trained via RL (without a supervised estimator).
Training uses batches of $256$ sequences of $32$ timesteps from the replay buffer, with initial hidden states stored in the buffer during the rollout~\parencite{kapturowski2019r2d2}.
As for ECRL, the critic is asymmetric and additionally receives the ground-truth state.

For the estimator baselines in \cref{tab:estimators-goal-rot}, the \textbf{Transformer-FM} backbone is a causal Transformer following nanoGPT~\parencite{karpathy2022nanogpt} with four layers, eight heads, embedding dimension $512$ and rotary position embeddings~\parencite{su2023roformerenhancedtransformerrotary}. The \textbf{GRU-FM} backbone has a single layer of hidden size $512$ and is trained from hidden states stored in the replay buffer~\parencite{kapturowski2019r2d2}.
Both are trained with the flow-matching loss supervised at every timestep of the sequence.

\section{FMDPF Details}
\label{app:fmdpf}
\subsubsection*{Architecture and Training}
We implement the observation encoder $H_{\ell}$, the denoiser $D_\ell$ and the dynamics model $\varphi$ as 4-layer residual networks with hidden sizes 512, 256 and 512, respectively, using inverted bottlenecks, LayerNorm and SiLU activations.
Flow times $\lambda$ are sampled from a logit-normal density during training~\parencite{esser2024scaling} and encoded by Fourier features. At inference, the flow integration grid is uniformly spaced with $J=10$ steps.
Both likelihood objectives~\cref{eq:fmdpf-nll,eq:fmdpf-dyn-nll} use the $\beta$-NLL formulation~\parencite{seitzer2022betanll} with $\beta_{\mathrm{nll}} = 0.5$.
The dynamics model is trained as an ensemble of $k=5$ networks on different subsets of the replay buffer $\mathcal{D}$.
At inference, particles are distributed among the ensemble members, injecting model uncertainty into the predicted particle set.
Orientations are predicted in the continuous representation of \textcite{zhou2019continuity}.
We normalize Euclidean state dimensions and observations per dimension and upweight the rotation component $p^{\mathrm{rot}}$ in the losses by a factor of $10$.
All models are trained with Adam with learning rate $2\cdot10^{-4}$ and $\beta = (0.9, 0.99)$.

\subsubsection*{Dynamics Inflation}
To allow the filter to put density mass on states consistent with observations even when the learned dynamics model is nearly deterministic, Bayesian filtering commonly inflates the dynamics noise~\parencite{thrun2005probabilistic}.
For the FMDPF, we scale the influence of the prior term based on the measurement innovation $\nu = \mu_{\varphi} \boxminus \mu_{\ell}$, akin to adaptive filtering~\parencite{magill1965optimal} or maneuvering target tracking~\parencite{kirubarajan2003kalman}:
when $\mu_{\ell}$ cannot be explained under the predictive distribution, the dynamics prior is distrusted in inverse proportion to its evidence.
Specifically, the nominal learned dynamics model is replaced with a Gaussian mixture prior~\parencite{alspach1972gaussiansum} per particle
\begin{equation}
  \begin{aligned}
  \varphi\big(z_1 \mid x_{t-1}^{(i)}, a_t\big) ={}& \rho_0\,
  \mathcal{N}_{\mathcal{X}}\big(z_1; \mu_{\varphi}, \Sigma_{\varphi}\big) \\
  &+ (1 - \rho_0)\,
  \mathcal{N}_{\mathcal{X}}\big(z_1; \mu_{\varphi}, \Sigma_{\varphi} +
  \Sigma_{\mathrm{c}}\big),
  \end{aligned}
  \label{eq:app-mixture-prior}
\end{equation}
where the second component inflates the prior by a constant $\Sigma_{\mathrm{c}} = \operatorname{diag}(\sigma_{\mathrm{c}}^2)$, and $\rho_0$ denotes the prior responsibility of the nominal component.
At each integration step along $\lambda$, we evaluate the fusion (\cref{eq:fmdpf-fuse}) under each component separately and compute the evidences $Z^{\mathrm{n}} = \mathcal{N}_{\mathcal{X}}\big(\nu; 0,\Sigma_{\ell} + \Sigma_{\varphi}\big)$ and $Z^{\mathrm{c}} = \mathcal{N}_{\mathcal{X}}\big(\nu; 0, \Sigma_{\ell} + \Sigma_{\varphi} + \Sigma_{\mathrm{c}}\big)$ of the nominal and the inflated branches, respectively.
The responsibility $\rho$ of the nominal component w.r.t.\ $\nu$ then follows in closed form~\parencite{magill1965optimal}:
\begin{equation}
  \rho = \operatorname{sigmoid}\!\left(\log \frac{\rho_0}{1 - \rho_0} +
  \frac{\log Z^{\mathrm{n}} - \log Z^{\mathrm{c}}}{\tau_{\rho}}
  \right),
  \label{eq:app-gate-resp}
\end{equation}
where the temperature $\tau_{\rho}$ is introduced such that at $\tau_{\rho}=1$ it is exactly the posterior probability.
The two separately fused branches are combined into a single Gaussian with weights $\rho$ and $1 - \rho$, respectively, by moment matching.

We tune the free parameters $\rho_0$, $\sigma_{\mathrm{c}}$ and $\tau_{\rho}$ online during the joint training process~(\cref{sec:inhand-loop}) by rolling out the filter (\cref{alg:fmdpf}) for one step from replayed particles and minimizing the energy score~\parencite{gneiting2007scoring} of the resulting particles by gradient descent.
In ablation experiments we later found that this end-to-end calibration is not strictly necessary for successful filtering in the studied tasks and only marginally improves final performance over fixing the values at $\rho_0=0.5$, $\Sigma_{\mathrm{c}}=I$ and $\tau_{\rho}=1$.

\subsubsection*{Comparison to DnPF}
The DnPF inference settings used in \cref{sec:results-estimators} were tuned offline on held-out rollouts of a policy learned with the FMDPF. The best configuration (in the notation of \textcite{roestel2026denoising}) was no guidance, and $10$ deterministic DDIM steps without warmstarting and a likelihood-constraint threshold of $\theta=1.5$ at penalty $1$, where the filter worked only for $\theta$ between about $1.25$ and $2$.
In contrast, the FMDPF with fixed inflation parameters (\cref{eq:app-mixture-prior,eq:app-gate-resp}) was robust to the choice of $\sigma_{\mathrm{c}}^2$ over about two orders of magnitude ($0.03$ to $3$) around the default $\sigma_{\mathrm{c}}^2=1$, and largely insensitive to $\rho_0$ (between $0.02$ and $0.98$) and $\tau_{\rho}$ (between $0.25$ and $4$).

\bibliographystyle{IEEEtranN}
\bibliography{references}

\end{document}